\documentclass[10pt,twocolumn,letterpaper]{article}

\usepackage[pagenumbers]{cvpr}
\PassOptionsToPackage{table}{xcolor}
\usepackage{caption}
\renewcommand{\paragraph}[1]{\vspace{.5em}\noindent\textbf{#1}}
\usepackage{amsmath,amssymb,amsfonts}
\usepackage{booktabs}
\usepackage{multirow}
\usepackage{colortbl}
\usepackage{graphicx}
\usepackage{xspace}
\usepackage{pifont}
\usepackage{placeins}
\usepackage{tikz}
\usepackage{xcolor}
\usetikzlibrary{calc,arrows.meta,decorations.pathreplacing}
\usepackage{pgfplots}
\pgfplotsset{compat=1.18}
\definecolor{cSeries1}{HTML}{2A78D6}
\definecolor{cSeries2}{HTML}{EB6834}
\definecolor{cReference}{HTML}{A9A8A2}

\definecolor{cvprblue}{rgb}{0.21,0.49,0.74}
\usepackage[pagebackref,breaklinks,colorlinks,allcolors=cvprblue]{hyperref}

\newcommand{\our}{ProtoLang\xspace}
\newcommand{\cmark}{\ding{51}}
\newcommand{\xmark}{\ding{55}}
\newcommand{\sig}{$^\dagger$}
\def\R{\mathbb{R}}
\def\V{\mathcal{V}}

\title{Words as Prototypes:\\ Learning, Localizing, and Explaining Named Visual Concepts}
\author{Andrzej Bedychaj$^{1}$ \quad Piotr W\'ojcik$^{2}$ \quad Kacper Jurek$^{3}$\\
Marcin {\fontencoding{T1}\selectfont Przewi\k{e}\'zlikowski}$^{4,1}$ \quad Jacek Tabor$^{1}$ \quad Marek \'Smieja$^{1}$\\[4pt]
{\normalsize $^{1}$Jagiellonian University in Krakow \quad $^{2}$Eindhoven University of Technology}\\
{\normalsize $^{3}$AGH University of Krakow \quad $^{4}$NASK -- National Research Institute}}

\begin{document}
\maketitle

\begin{abstract}
No existing family of interpretable vision models combines three properties, namely localizing its evidence, explaining in words, and accepting any text as a query.
Prototype networks point to the image regions behind a decision, but their prototypes are unnamed.
Concept bottlenecks explain in words, but rarely say where a concept is.
Grounding models localize any text, but do not explain their output in words.
We introduce \our{}, a model whose prototypes are words.
A learned grounding function maps the CLIP embedding of each word into the patch space of a DINOv2 backbone, so every word gets its own activation map and any text, up to a whole referring expression, can be queried in the same way.
\our{} learns from caption words alone, with no boxes, masks, class labels or curated concept lists.
Since each word is scored by its few most activated patches, the model can raise the words of an image's captions only by finding the patches that show them, so localization emerges from training.
On zero-shot referring segmentation, \our{} matches a point-supervised grounder, and on Broden its maps localize named concepts better than concept-explanation methods built on CLIP.
On CUB-200, its words form a concept bottleneck that is more accurate than a spatial one on the same backbone and relies on the regions its maps highlight.
\our{} thus offers a single representation that names what an image contains, shows where each name applies, and accepts any text as a query.
\end{abstract}

\section{Introduction}
\label{sec:intro}

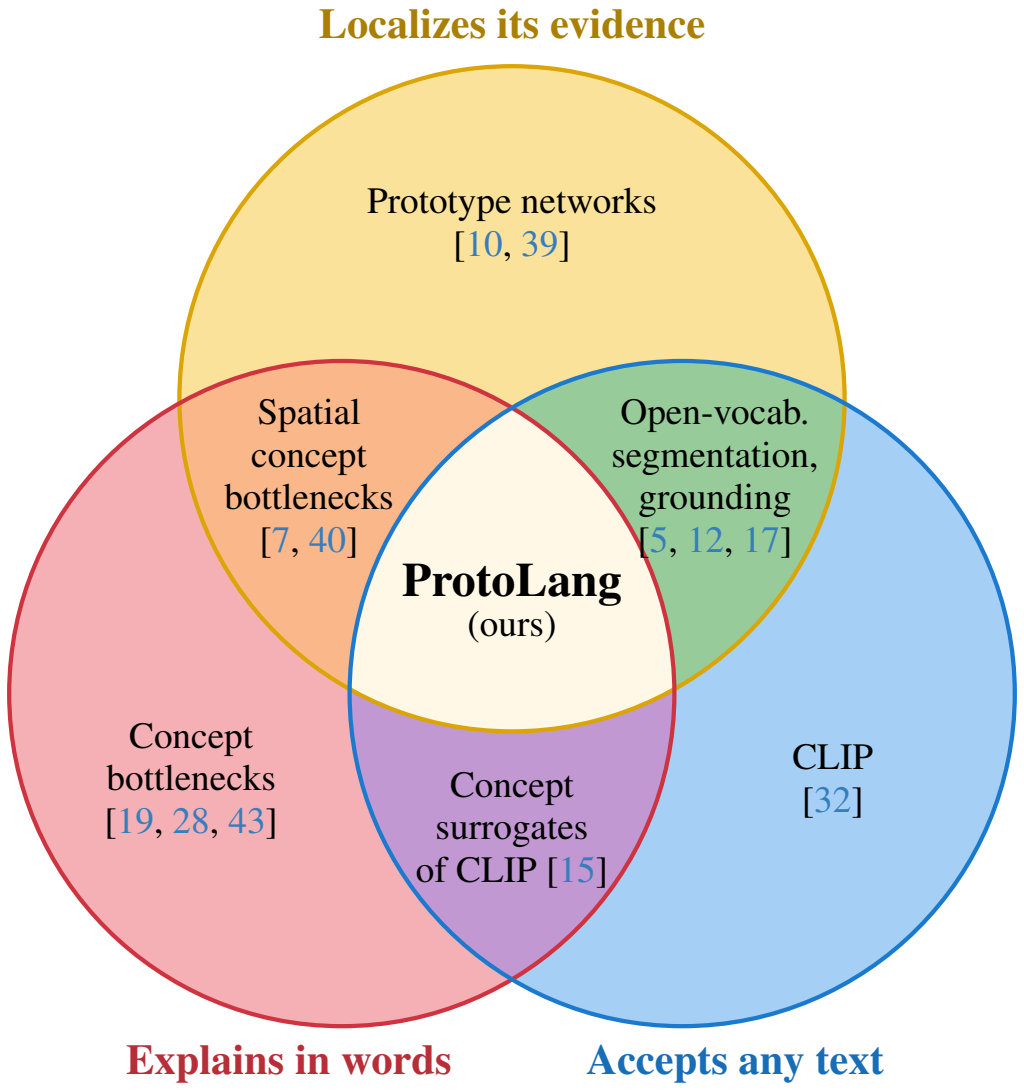
\begin{figure}[t]
\centering
\begin{tikzpicture}[font=\scriptsize, every node/.style={align=center, inner sep=1pt}]
  \def\R{2.2}
  \def\d{1.3}
  \definecolor{cWhere}{HTML}{F2B705}
  \definecolor{cWords}{HTML}{E63946}
  \definecolor{cText}{HTML}{1E88E5}
  \definecolor{cWhereWords}{HTML}{F57C2B}
  \definecolor{cWhereText}{HTML}{43A047}
  \definecolor{cWordsText}{HTML}{8E44AD}
  \definecolor{cCream}{HTML}{FFF8E7}
  \coordinate (A) at (90:\d);
  \coordinate (B) at (210:\d);
  \coordinate (C) at (330:\d);
  \fill[cWhere!40] (A) circle (\R);
  \fill[cWords!40] (B) circle (\R);
  \fill[cText!40] (C) circle (\R);
  \begin{scope}\clip (A) circle (\R); \fill[cWhereWords!55] (B) circle (\R); \end{scope}
  \begin{scope}\clip (A) circle (\R); \fill[cWhereText!55] (C) circle (\R); \end{scope}
  \begin{scope}\clip (B) circle (\R); \fill[cWordsText!55] (C) circle (\R); \end{scope}
  \begin{scope}\clip (A) circle (\R); \clip (B) circle (\R); \fill[cCream] (C) circle (\R); \end{scope}
  \draw[cWhere!90!black, thick] (A) circle (\R);
  \draw[cWords!90!black, thick] (B) circle (\R);
  \draw[cText!90!black, thick] (C) circle (\R);
  \node[font=\footnotesize\bfseries, text=cWhere!70!black] at ($(A)+(0,\R+0.28)$) {Localizes its evidence};
  \node[font=\footnotesize\bfseries, text=cWords!80!black, anchor=north] at ($(B)+(-0.35,-\R-0.08)$) {Explains in words};
  \node[font=\footnotesize\bfseries, text=cText!80!black, anchor=north] at ($(C)+(0.35,-\R-0.08)$) {Accepts any text};
  \node at (90:2.45) {Prototype networks\\\cite{protopnet,mcpnet}};
  \node at (210:2.45) {Concept\\bottlenecks\\\cite{cbm,lfcbm,labo}};
  \node at (330:2.45) {CLIP\\\cite{clip}};
  \node at (150:1.55) {Spatial\\concept\\bottlenecks\\\cite{salfcbm,dotcbm}};
  \node at (30:1.55) {Open-vocab.\\segmentation,\\grounding\\\cite{sag,ctrlo,barsellotti2025talking}};
  \node at (270:1.55) {Concept\\surrogates\\of CLIP \cite{explainr}};
  \node at (0,-0.05) {{\small\bfseries \our{}}\\[-0.5pt]{\scriptsize (ours)}};
\end{tikzpicture}
\caption{\textbf{\our{} unites three properties of interpretable vision models.}
Each circle collects the methods with one property, and each overlap the methods with two.
\our{} represents an image by words, each with its own activation map, which places it in all three sets.}
\label{fig:teaser}
\end{figure}

Vision models that are interpretable by design come in two families, and each gives something up.
Prototype networks \cite{protopnet} explain a decision by pointing to image regions that resemble learned prototypes.
The reasoning is spatial, but a prototype is an unnamed part of an image that a human has to interpret after training.
Concept bottleneck models \cite{cbm,lfcbm,explainingclip} take the opposite route and explain in words.
They usually work over a global image embedding and a predefined concept list, so they cannot say where a concept is.
Spatial concept bottlenecks \cite{salfcbm,dotcbm} combine the two families by attaching a map to every concept, but they are trained for one task over one fixed concept list.
Neither their concepts nor their maps extend to new language without retraining.

Grounding models cover a different pair of properties.
Given an image and a referring expression, they return the region the expression names, so they localize and accept any text.
Most are trained on boxes or masks drawn by hand, an annotation that does not scale.
Weakly supervised grounders \cite{sag,ctrlo} learn from image-text pairs instead, with at most a few annotated points.
What they expose, however, is a slot vector or a heatmap whose meaning is not stated in words.
No existing family localizes its evidence, explains it in words and accepts any text at once (\cref{fig:teaser}).

We argue that this trade-off is not fundamental and that it disappears once the prototype is defined to be a word.
Our model, \our{}, keeps the spatial matching of prototype networks but replaces each learned prototype with a word from a vocabulary extracted automatically from captions.
A frozen CLIP text encoder \cite{clip} embeds the word, and a small learned grounding function maps the embedding into the patch space of a DINOv2 vision transformer \cite{dinov2}, where comparing it with every patch gives the word's activation map.
A prototype therefore needs no labeling after training, because it is named from the outset.
Because the grounding function accepts arbitrary text, the model can ground a previously unseen referring expression by treating the entire expression as a single query prototype.

\our{} is trained without any localization signal.
For each Visual Genome image \cite{visualgenome}, we sample a few of its region descriptions and ask the model to place its image-level word distribution on the words they contain.
This target says which words describe the image, not where they are.
The objective is global, while the mechanism it drives is local.
A word's image-level score pools only its $k$ most activated patches, so the objective rewards finding the patches that support the right words, and grounding emerges as a by-product.
Two regularizers used in self-supervised learning \cite{swav,koleo,dinov2} keep the model from explaining every image with the same few frequent words.

\begin{figure}[t]
\centering
\includegraphics[width=\linewidth]{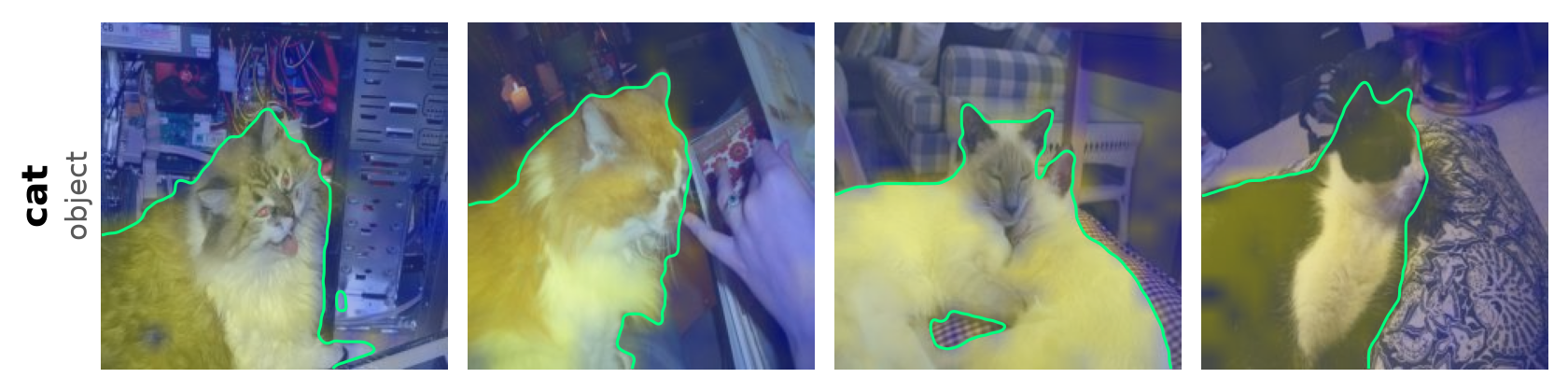}\\[1pt]
\includegraphics[width=\linewidth]{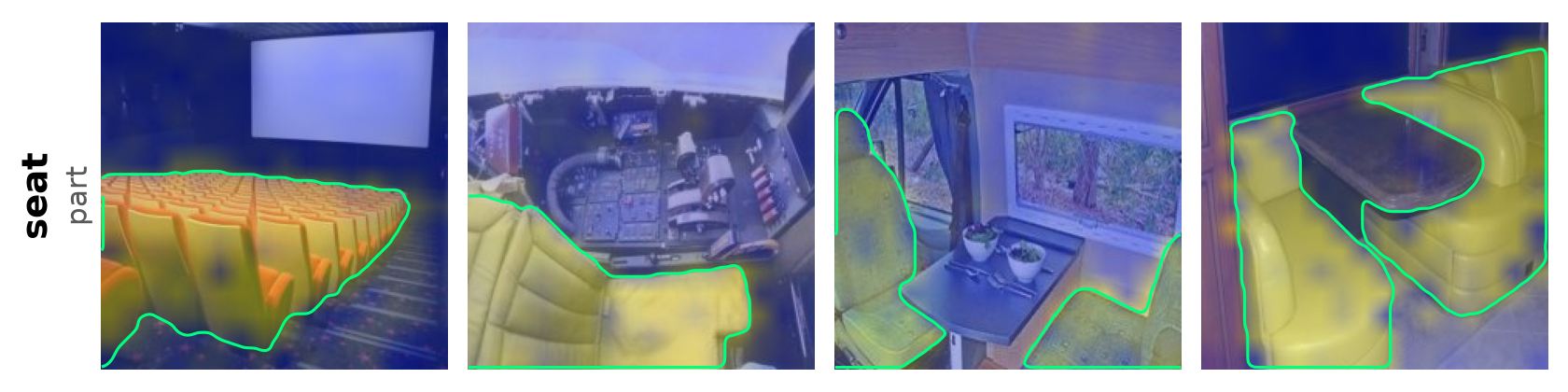}\\[1pt]
\includegraphics[width=\linewidth]{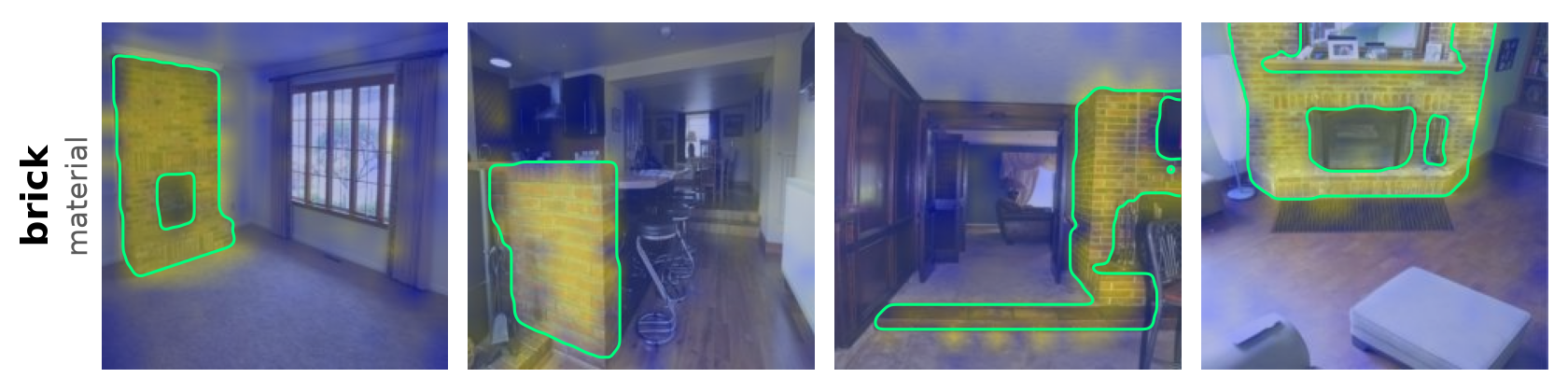}\\[1pt]
\includegraphics[width=\linewidth]{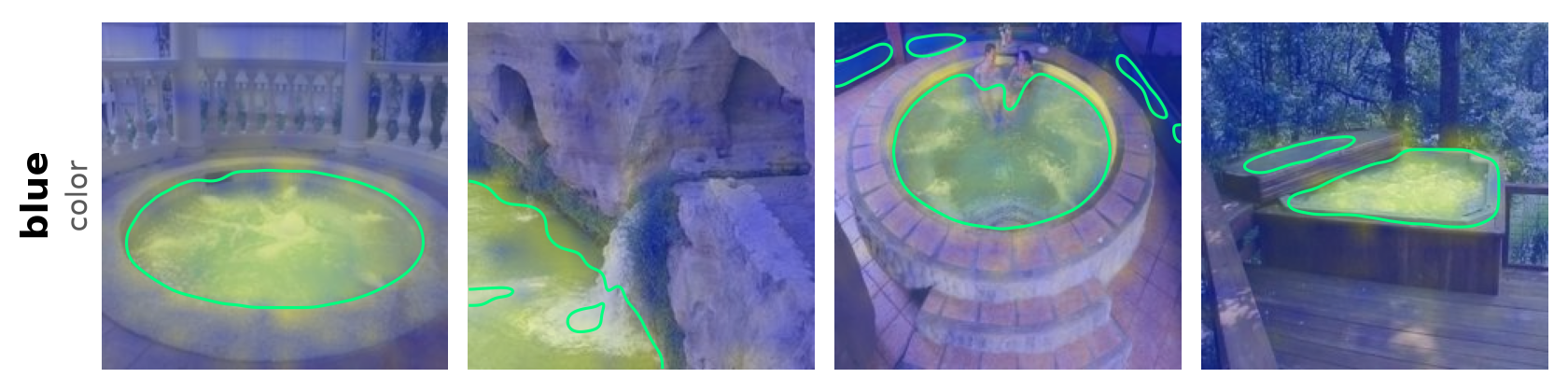}
\caption{\textbf{One word, one map.}
Each row queries \our{} with a single Broden concept name, one of each type: an object (\emph{cat}), a part (\emph{seat}), a material (\emph{brick}) and a color (\emph{blue}).
Every map comes from the name alone, with no selection among candidate maps and no training on Broden's concept list.
Maps go from low (blue) to high (yellow), and the ground truth is outlined in green.}
\label{fig:broden_retrieval}
\end{figure}

We test this design with three claims, each with a prediction.
First, if the activation maps are grounded rather than incidental, a referring expression passed through the grounding function should find the object it names.
Evaluated zero-shot on RefCOCO, RefCOCO+ \cite{refcoco} and RefCOCOg \cite{refcocog}, \our{} matches CTRL-O \cite{ctrlo}, although CTRL-O also relies on point supervision.
Same-backbone controls show that this accuracy comes from our training.
With a random grounding function, the model does no better than predicting the whole image.
Grounding also emerges from Flickr captions \cite{flickr30k}, and it does not depend on the images that Visual Genome shares with the test sets.

Second, if each word is grounded on its own, querying the model with a single concept name should localize that concept.
On Broden \cite{netdissect}, the maps localize named concepts better than concept-explanation methods built on CLIP \cite{cefam} (\cref{fig:broden_retrieval}).
Their Normalized Region Accuracy (NRA) is 0.409, against at most 0.273.

Third, if the words are useful concepts, a classifier should be able to reason over them, and its explanations should be faithful.
On CUB-200 \cite{cub}, after distilling CLIP's scores for bird-attribute phrases, the words form a sparse concept bottleneck.
It is more accurate than a spatial concept bottleneck \cite{salfcbm} on the same backbone.
Its concept scores track human attribute labels as closely as those of CLIP, the model they are distilled from.
Deleting the regions the maps highlight changes the prediction far more than deleting random ones.

\noindent Our contributions are as follows:
\begin{itemize}
    \item \textbf{Words as grounded prototypes}, learned from caption words alone by matching a top-$k$ pooled word distribution, with no boxes, masks, class labels or curated concept lists.

    \item \textbf{One representation, three uses}: the same grounding function names what an image contains, localizes each name, and grounds free-form referring expressions.

    \item \textbf{Controls and faithfulness tests} showing that the grounding comes from our training and that the explanations point to the evidence the classifier uses.
\end{itemize}

\section{Related Work}
\label{sec:related}

\paragraph{Where the concepts come from.}
Prototype networks such as ProtoPNet \cite{protopnet} and MCPNet \cite{mcpnet} learn their prototypes from class labels, so a prototype has no name until a human interprets it.
Concept bottleneck models \cite{cbm} start from names instead.
Their concepts are annotated by hand \cite{cbm} or generated by a language model and scored with CLIP \cite{lfcbm,labo}.
Concept-based explanations of CLIP \cite{explainr,explainingclip} likewise explain its predictions and representations through named concepts.
In all of these, the concept set is fixed before training and tied to one task.
\our{} takes its concepts from the words of captions, so each prototype is named from the start and the set grows with the corpus.

\paragraph{Where the concepts are.}
Most concept bottlenecks score concepts on a global image embedding and cannot say where a concept is.
Spatial concept bottlenecks such as SALF-CBM \cite{salfcbm} and DOT-CBM \cite{dotcbm} attach a map to every concept, but each map comes from a bottleneck trained for one task and one concept list.
In \our{}, every map comes from the same grounding function, which also accepts words outside the vocabulary and whole sentences.

\paragraph{How grounding is learned.}
Weakly supervised grounders learn referring segmentation from image-expression pairs, usually those of the target benchmark \cite{strudel2022weaklysupervisedsegmentationreferringexpressions,liu2023referringimagesegmentationusing,sag}.
CTRL-O \cite{ctrlo} conditions object-centric slots on language and adds a point on every referred object.
Methods that align text with patch features \cite{mukhoti2022openvocabularysemanticsegmentation,barsellotti2025talking,filip,sparc} contrast whole captions across images.
\our{} instead matches, within each image, a distribution over the individual words of its captions.
Its top-$k$ pooling plays the role of multiple-instance learning in early word detectors trained on captions \cite{fang2015captionsvisualconcepts}.

\cref{fig:teaser} places these approaches by the properties they provide, and \cref{sec:supp-related} describes the individual methods in more detail.

\section{Method}
\label{sec:method}

\begin{figure*}[t]
\centering
\resizebox{\textwidth}{!}{\input{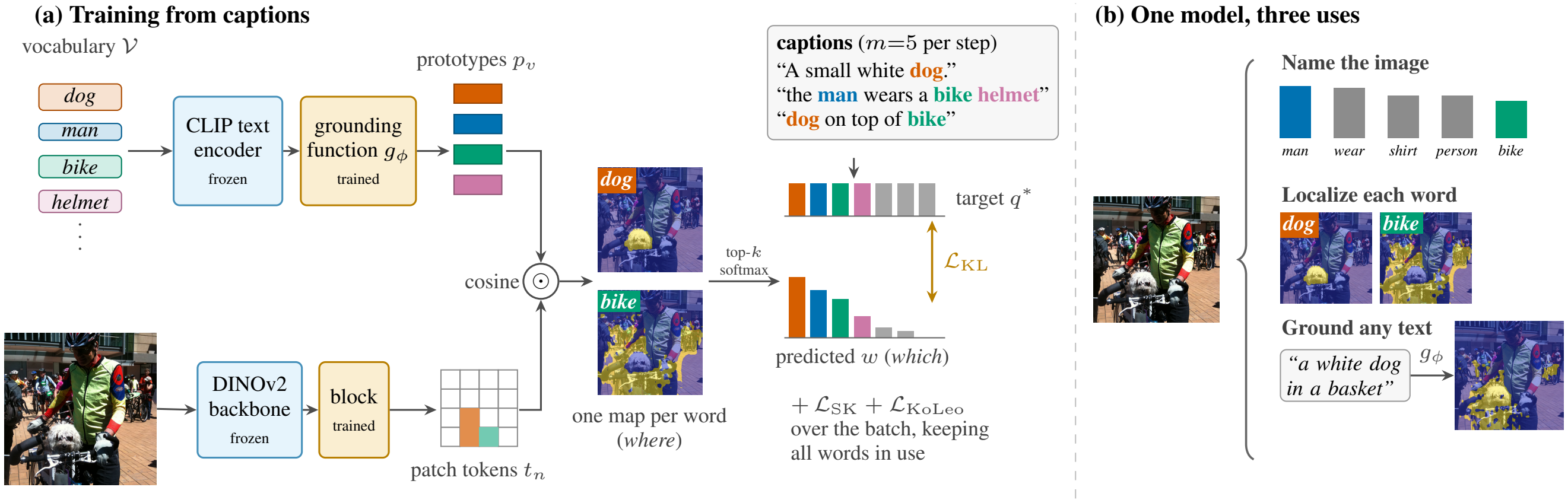}}
\caption{\textbf{Overview of \our{}.}
(a) A frozen DINOv2 backbone with one trainable block encodes the image into patch tokens, and the frozen CLIP text encoder followed by the trainable grounding function $g_\phi$ turns each vocabulary word into a prototype.
Cosine similarity gives one activation map per word (\emph{where}), and top-$k$ pooling with a softmax gives the word distribution $w$ (\emph{which}).
Training matches $w$ to the words of the image's captions ($\mathcal{L}_{\mathrm{KL}}$), with two regularizers over the batch, and uses no boxes, masks or class labels.
(b) At test time, the same computation names the image, localizes each word, and grounds any text passed through $g_\phi$.
The maps and top words are outputs of the final model on a Visual Genome image, and the captions are its own region descriptions.}
\label{fig:method}
\end{figure*}

\our{} represents an image as a distribution over words, each grounded in the image by its own activation map (\cref{fig:method}).
The words and regions the model predicts are the same ones that explain its prediction, so no post-hoc explanation step is needed.
We describe the model in the order it runs.
We encode the image into patch tokens and the vocabulary into word prototypes.
We compare the two to obtain an activation map per word and an image-level word distribution, and we train this distribution from captions.
The same computation then identifies concepts present in an image, localizes individual concepts, and grounds free-form referring expressions.

\paragraph{Training vocabulary and query interface.}
The \emph{training vocabulary} $\V=\{v_1,\dots,v_V\}$ is finite and contains the nouns, verbs and adjectives of the training captions, extracted by part-of-speech tagging and lemmatization.
It is never curated by hand and grows with the corpus.
The \emph{query interface} is open, since at test time the grounding function accepts any text the CLIP text encoder accepts, including words outside $\V$ and whole sentences.
When we call \our{} open-vocabulary, we refer to the query interface.

\paragraph{Encoding images and words.}
An image $x$ is encoded by a DINOv2 ViT-L/14 \cite{dinov2} with registers \cite{darcet2024vision}, whose pretrained blocks are frozen, followed by one appended trainable transformer block. The result is a set of patch tokens $t_1,\dots,t_{N_p}\in\R^D$ ($D{=}1024$).
Freezing the backbone preserves its pretrained features, while the added block lets them adapt to grounding without tuning the whole network.
Each word $v$ is embedded once by the frozen CLIP ViT-B/32 text encoder \cite{clip}, $c_v=e_T(v)\in\R^{512}$, and mapped into the patch space by the grounding function $g_\phi$, a two-layer MLP with batch normalization and a ReLU:
\begin{equation}
  h_v = g_\phi\!\left(c_v/\lVert c_v\rVert\right),\qquad p_v = h_v/\lVert h_v\rVert \in \R^{D}.
  \label{eq:prototype}
\end{equation}
The frozen $c_v$ preserves the meaning of the word, while the learned $g_\phi$ adapts it to how the word looks in patch space, so a prototype is both a word and a visual template.

\paragraph{From patches to a word distribution.}
With $\hat t_n=t_n/\lVert t_n\rVert$, we calculate the similarities $s_{n,v}=\hat t_n^\top p_v$ between patches and words. This gives us a matrix $\mathbf S\in\R^{N_p\times V}$ whose column $v$ is the activation map of word $v$ that records how strongly, and where, the word is expressed in the image. The image-level score of a word averages the $k$ largest entries of its map, and a softmax with temperature $\tau$ turns the scores into a distribution over the vocabulary:
\begin{equation}
  z_v=\frac1k\!\!\sum_{n\in\mathrm{top}\text{-}k(s_{\cdot,v})}\!\! s_{n,v},\qquad
  w=\mathrm{softmax}(\mathbf z/\tau).
  \label{eq:topk}
\end{equation}
Averaging only the strongest patches reflects that a word is usually supported by a small region, and keeps the score robust to individual noisy patches.
Together, $w$ names the image and $\mathbf S$ places each name.
Because every coordinate of $w$ is a word, $w$ also defines a predicted text embedding $\hat e=\sum_v w_v c_v/\lVert\sum_v w_v c_v\rVert$, which we later use for regularization.

\paragraph{Training objective.}
At every iteration, we sample $m{=}5$ region captions
for each training image $i$ and collect the set $\V_i\subseteq\V$ of vocabulary words they contain, and set a uniform target distribution over these words, $q^\ast_v=1/|\V_i|$ for $v\in\V_i$ and $0$ otherwise.
Because the captions are redrawn every time the image is seen, the target rotates through different phrases of the image's own captions rather than fixing one weighting of them.
We train the model by minimizing the Kullback--Leibler divergence between this target and the predicted distribution $w$,
\begin{equation}
  \mathcal L_{\mathrm{KL}}=\mathrm{KL}(q^\ast\Vert w)=-\frac{1}{|\V_i|}\sum_{v\in\V_i}\log w_v+\mathrm{const}.
  \label{eq:kl}
\end{equation}
Because $q^\ast$ is fixed, this loss equals, up to a constant, the cross-entropy over the caption words. It is computed from image-level scores only.

The loss guides the model in identifying which words describe the image, but not where they are.
We attribute the localization to how the scores are formed.
Since $z_v$ averages only the $k$ highest similarities of word $v$, the loss changes $w_v$ only through these $k$ patches.
It pulls the prototype of each caption word toward the patches that currently match it best and pushes every other word away from its own best-matching patches.
A word is in the target of the images that show it and absent from those that do not, and the patches that separate the two groups are the ones showing what the word names.
Take \emph{dog}, and suppose its best-matching patches in a park image are grass.
Grass also appears in many images without a dog, where the loss pushes the score of \emph{dog} down, so grass is a poor match on average.
Only the patches showing the dog itself appear exactly when the word does, and the prototype of \emph{dog} moves toward them.
Matching the target across the training set therefore favors prototypes that align with exactly those patches, so each word's activation map comes to localize it, although training uses no boxes or masks.
The same mechanism lets word detectors trained by multiple-instance learning localize the words of image-level captions \cite{fang2015captionsvisualconcepts}.
A target over individual words also outperformed treating each caption as a single unit (\cref{sec:supp-ablations}).

A distribution-matching objective admits a degenerate solution in which every image is explained by the same few frequent words.
We prevent it with two regularizers used in DINOv2 \cite{dinov2}, computed over a batch of $B$ images.
The Sinkhorn--Knopp term \cite{swav} stacks the image-level scores into $\mathbf Z\in\R^{B\times V}$ and computes a balanced assignment
\begin{equation}
  Q=\operatorname*{argmax}_{Q\in\mathcal U}\ \langle Q,\mathbf Z\rangle+\gamma H(Q)
  \label{eq:sk}
\end{equation}
over $\mathcal U=\{Q\ge0:\ Q\mathbf 1_V=\mathbf 1_B,\ Q^\top\mathbf 1_B=\tfrac BV\mathbf 1_V\}$, where $H(Q)=-\sum_{i,v}Q_{iv}\log Q_{iv}$ is the entropy of the assignment.
We compute $Q$ with three alternating normalizations of $\exp(\mathbf Z/\gamma)$ and treat it as a fixed target, with no gradient flowing through it.
The predictions are pulled toward this assignment, and the KoLeo term \cite{koleo} keeps each predicted text embedding away from its nearest neighbor in the batch:
\begin{align}
  \mathcal L_{\mathrm{sk}} &= -\frac1B\sum_{i=1}^B\sum_{v=1}^V Q_{iv}\log w_{i,v},\label{eq:skloss}\\
  \mathcal L_{\mathrm{koleo}} &= -\frac1B\sum_{i=1}^B \log \min_{j\neq i}\ \lVert \hat e_i-\hat e_j\rVert_2 .\label{eq:koleo}
\end{align}
The first term keeps the whole vocabulary in use, since no word can absorb a disproportionate share of the batch, and the second keeps the predicted embeddings from collapsing onto a few points.
We write $\mathcal L_{\mathrm{DINO}}=\lambda_{\mathrm{sk}}\mathcal L_{\mathrm{sk}}+\lambda_{\mathrm{koleo}}\mathcal L_{\mathrm{koleo}}$.
The full objective is $\mathcal L=\mathcal L_{\mathrm{KL}}+\mathcal L_{\mathrm{DINO}}$.
Its terms were ablated with an initial implementation of \our{} (\cref{sec:supp-ablations}).

Only $g_\phi$ and the appended block are trained.
The CLIP text encoder and the DINOv2 backbone stay frozen, which keeps the prototypes anchored in CLIP's semantic space.

\paragraph{Inference.}
At inference, a single forward pass gives both readings.
The largest entries of $w$ name the image, and the corresponding columns of $\mathbf S$ show where each name applies.
To ground a referring expression, we embed the whole expression with $e_T$, map it with $g_\phi$ to one query prototype, rescale its activation map to $[0,1]$ per image, and threshold it.
Because the backbone is a vision transformer, the maps can be computed at a higher input resolution than in training by interpolating the positional embeddings, with no retraining.
Description, localization and zero-shot grounding are therefore three results of a single computation.

\begin{table*}[t]
\centering
\small
\setlength{\tabcolsep}{3.2pt}

\caption{
\textbf{Zero-shot referring segmentation} (mIoU, \%).
\our{} matches the point-supervised CTRL-O at its
published threshold on average and outperforms
text-supervised methods across all splits.
}
\label{tab:ris}

\begin{tabular}{l c l c ccc ccc c c}
\toprule
& & & &
\multicolumn{3}{c}{RefCOCO} &
\multicolumn{3}{c}{RefCOCO+} &
RefCOCOg & \\
\cmidrule(lr){5-7}
\cmidrule(lr){8-10}
\cmidrule(lr){11-11}
Method & Sup. & Training data & FT &
val & testA & testB &
val & testA & testB &
val & mean \\
\midrule

GroupViT$^\ast$ \cite{groupvit}
& $\mathcal T$ & CC12M+YFCC & \xmark
& 8.0 & 6.2 & 10.5 & 8.5 & 6.8 & 10.6 & 10.7 & 8.8 \\

GroupViT$^\ast$ \cite{groupvit}
& $\mathcal T$ & CC12M+YFCC & \cmark
& 10.8 & 11.1 & 11.3 & 11.1 & 10.8 & 11.8 & 12.8 & 11.4 \\

MaskCLIP$^\ast$ \cite{maskclip}
& $\mathcal T$ & WIT & \xmark
& 11.5 & 11.9 & 12.1 & 11.9 & 12.0 & 12.6 & 12.7 & 12.1 \\

MaskCLIP$^\ast$ \cite{maskclip}
& $\mathcal T$ & WIT & \cmark
& 19.5 & 18.7 & 21.4 & 20.0 & 18.9 & 21.5 & 21.1 & 20.2 \\

SaG \cite{sag}
& $\mathcal T$ & target split & \cmark
& 19.9 & 20.9 & 19.4 & 19.9 & 20.4 & 20.0 & 21.1 & 20.2 \\

CTRL-O \cite{ctrlo}
& $\mathcal T{+}\mathcal P$ & VG + COCO & \xmark
& 22.1 & \textbf{22.9} & \textbf{22.1}
& 21.1 & 22.0 & 20.4 & \textbf{23.9} & \textbf{22.1} \\

CE-FAM \cite{cefam}
& $\mathcal I$ & ImageNet (ResNet-18, CLIP) & \xmark
& 15.9 & 14.2 & 17.9 & 16.0 & 14.5 & 18.7 & 17.9 & 16.4 \\

\rowcolor{gray!15}
\textbf{\our{}}
& $\mathcal T$ & VG (DINOv2, CLIP) & \xmark
& \textbf{22.2} & \textbf{22.9} & 21.8
& \textbf{21.8} & \textbf{22.5} & \textbf{21.8}
& 21.6 & \textbf{22.1} \\

\midrule

$\Delta$ \our{} $-$ CTRL-O
& & & &
0.0 & 0.0 & $-$0.3
& +0.7\sig & +0.5 & +1.4\sig
& $-$2.3\sig & 0.0 \\

$\Delta$ \our{} $-$ SaG
& & & &
+2.3\sig & +2.1\sig & +2.4\sig
& +1.9\sig & +2.1\sig & +1.8\sig
& +0.6\sig & +1.9 \\

\bottomrule
\end{tabular}

\vspace{4pt}

\begin{minipage}{\linewidth}
\footnotesize
\raggedright
\textbf{Notes.}
\textbf{Sup.} denotes supervision:
text only ($\mathcal T$),
text and object points ($\mathcal T{+}\mathcal P$),
or CLIP image embeddings ($\mathcal I$).
\textbf{FT} indicates training or fine-tuning
on the target benchmark.
$^\ast$ Results are copied from \cite{sag}
and use mIoU averaged per image.
All other results use mIoU averaged per expression.
SaG is retrained using its authors' code,
CTRL-O is evaluated using its released checkpoint,
and CE-FAM is evaluated at its training resolution
of 224\,px.
Best results per column are in bold.
\sig indicates a paired difference whose
95\% confidence interval excludes zero.
The 95\% confidence intervals for \our{}
range from $\pm 0.4$ to $\pm 0.9$ across splits.
See \cref{sec:supp-ris} for details.
\end{minipage}

\end{table*}

\section{Experiments}
\label{sec:exp}

We ask three questions about the model.
Do its maps find what a free-text query names (\cref{sec:ris})?
Does a single word, queried on its own, localize the concept it names (\cref{sec:broden})?
And can its words serve as the concepts of a classifier whose explanations are valid and faithful (\cref{sec:cub})?
Unless stated otherwise, we use the model trained on Visual Genome (VG) region descriptions \cite{visualgenome} for 30 epochs.
Its training vocabulary has 15,858 words.
We use $m{=}5$, $k{=}5$, $\tau{=}0.2$, $\gamma{=}0.1$, $\lambda_{\mathrm{sk}}{=}\lambda_{\mathrm{koleo}}{=}0.1$ and a batch size of 64.
Code and trained models will be released.
We report 95\% bootstrap confidence intervals obtained by resampling images.
For differences between methods, we use paired bootstrap resampling, with the same sampled images for both methods.
A query map is rescaled to $[0,1]$ per image and thresholded at 0.6, a value chosen once on RefCOCO val and used for every split.
Where a figure shows the resulting mask, the region inside it is yellow and the rest is blue.

\subsection{Zero-shot referring segmentation}
\label{sec:ris}

If the word maps are truly grounded, a whole referring expression, passed through the grounding function as one query, should land on the object it names.
\our{} never sees a referring expression during training, so this is a zero-shot test of its grounding.

\paragraph{Setup.}
We follow the zero-shot protocol of CTRL-O \cite{ctrlo} on RefCOCO, RefCOCO+ \cite{refcoco} and RefCOCOg (Google split) \cite{refcocog}.
Maps are computed at 672\,px, and we report the mean IoU over all expressions.
The closest competitors are two weakly supervised grounders, which we re-evaluate under this protocol because their published numbers use other ones (\cref{sec:supp-ris}).
SaG \cite{sag} learns from text alone, and we retrain it on each benchmark's own expressions with its authors' code.
CTRL-O also learns from a point on every referred object, a localization signal that \our{} never receives, and we evaluate its released checkpoint.
Both are scored at 0.5, the natural cut of their maps and the threshold of their own protocols.
\Cref{sec:supp-ris} also reports their tuned versions.
For reference, we add CE-FAM \cite{cefam}, which reads concept maps out of a classifier, and two open-vocabulary segmenters \cite{groupvit,maskclip} with the numbers reported by SaG.

\begin{table}[t]
\centering\small\setlength{\tabcolsep}{3pt}
\caption{\textbf{Where the grounding comes from} (mIoU, \%).
RefCOCO and RefCOCOg are val splits, and Mean averages all seven splits.
\emph{Block disabled} makes the appended block the identity at test time, and \emph{mean pooling} retrains the model with word scores averaged over all patches.
The overlap rows drop the test images shared with Visual Genome, or retrain without them.}
\label{tab:controls}
\begin{tabular}{lccc}
\toprule
Model & RefCOCO & RefCOCOg & Mean \\
\midrule
\multicolumn{4}{l}{\emph{Reference masks}} \\
\quad Whole image & 11.3 & 11.2 & 11.6 \\
\quad Center prior & 14.2 & 14.4 & 14.8 \\
\midrule
\multicolumn{4}{l}{\emph{\our{}}} \\
\quad Random $g_\phi$, trained block & 11.2 & 11.4 & 11.6 \\
\quad Trained $g_\phi$, block disabled & 17.4 & 18.3 & 17.8 \\
\quad Mean pooling, no top-$k$ & 13.1 & 12.2 & 13.2 \\
\rowcolor{gray!15}\quad Full model & 22.2 & 21.6 & 22.1 \\
\midrule
\multicolumn{4}{l}{\emph{Image overlap with Visual Genome}} \\
\quad Overlap-free test sets & 22.1 & 21.9 & 22.3 \\
\quad Overlap-free training set & -- & -- & 22.1 \\
\midrule
\multicolumn{4}{l}{\emph{Other training captions}} \\
\quad Flickr captions & 19.4 & 18.0 & 19.3 \\
\quad Flowers-102 descriptions & 11.9 & 11.9 & 12.2 \\
\bottomrule
\end{tabular}
\end{table}

\paragraph{Results.}
\our{} grounds referring expressions as well as CTRL-O, without the points that CTRL-O learned from (\cref{tab:ris}).
The two are level on average, with \our{} ahead on two RefCOCO+ splits and behind on RefCOCOg, whose expressions are the longest.
SaG learns from text alone, like \our{}, and here the gap is clear.
\our{} is ahead on every split, although SaG is trained on each benchmark's own expressions and \our{} on none of them.
The open-vocabulary segmenters stay behind even after fine-tuning on the benchmark, and maps read out of a classifier, as in CE-FAM, fall well short of both grounders.

\begin{figure}[t]
\centering
\includegraphics[width=\linewidth]{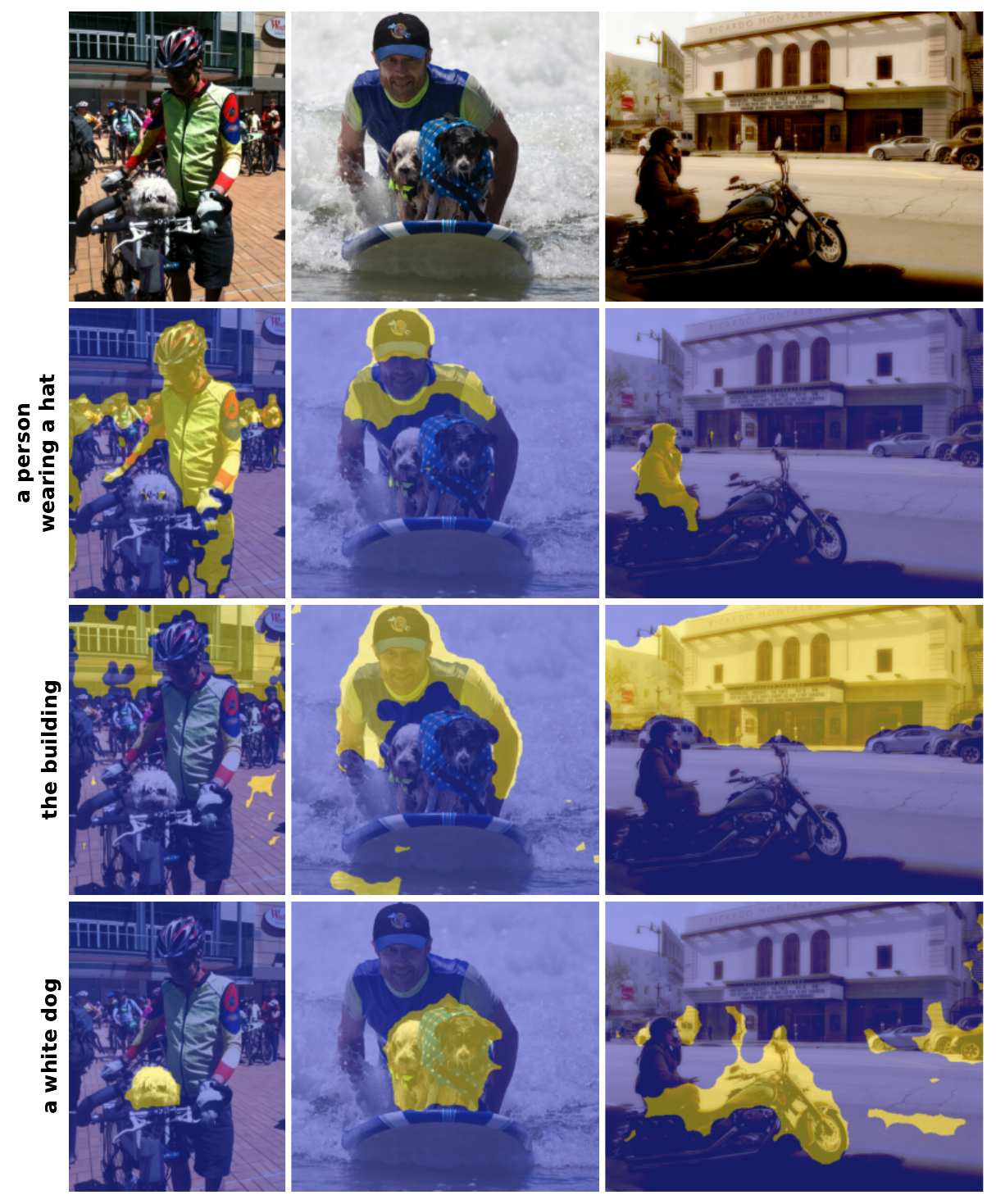}
\caption{\textbf{Grounding free-text phrases.}
Each row queries \our{} with one phrase on the three Visual Genome images of the top row.
A phrase present in an image marks whole objects, such as the cyclists, the surfer and the motorcyclist for \emph{a person wearing a hat}.
A phrase absent from an image still marks its closest region, such as the surfer for \emph{the building}, because each map is normalized per image.}
\label{fig:grounding}
\end{figure}

\begin{figure}[t]
\centering
\includegraphics[width=0.49\linewidth]{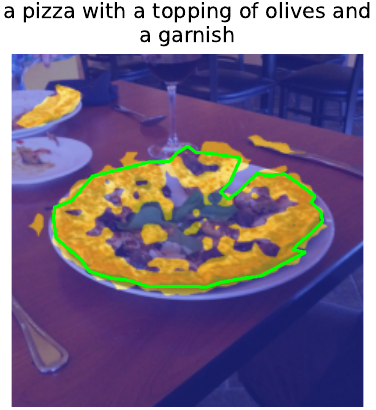}\hfill
\includegraphics[width=0.49\linewidth]{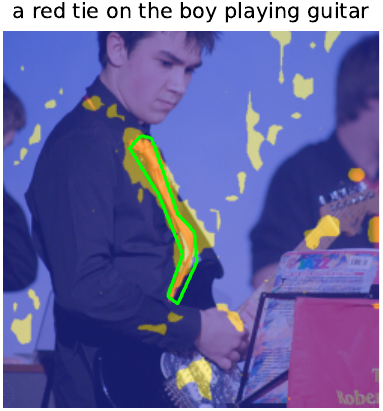}\\[4pt]
\includegraphics[width=0.49\linewidth]{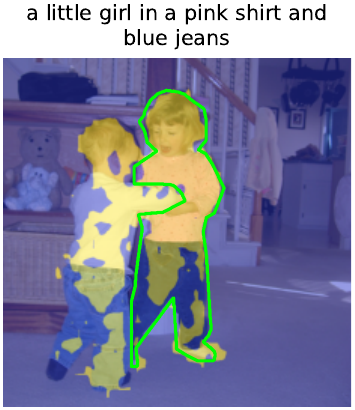}\hfill
\includegraphics[width=0.49\linewidth]{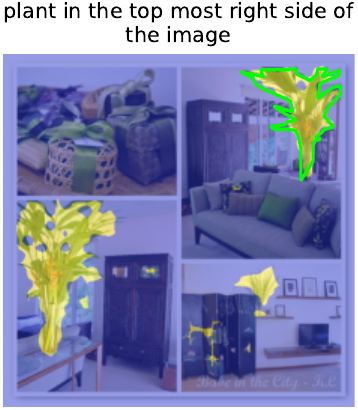}
\caption{\textbf{Long referring expressions} (RefCOCOg val).
The ground truth is outlined in green.
Top: the referent is found.
Bottom: every instance of the named kind is marked.}
\label{fig:refcocog}
\end{figure}

\paragraph{Where the grounding comes from.}
This result invites two doubts.
Perhaps the frozen DINOv2 and CLIP features already ground text, or perhaps the model has simply seen the test images.
\Cref{tab:controls} rules out both.
With a random grounding function, the model does no better than predicting the whole image, so the frozen features do not ground expressions by themselves.
The trained grounding function alone recovers most of the gap, even with the appended block disabled, and the block supplies the rest.
Training also depends on how the word scores are pooled.
Averaging them over all patches instead of the top $k$ lowers the mean from 22.1 to 13.2, below the center prior, and costs 7--11 points on every split (\cref{sec:supp-ablations}).
This supports our account of why localization emerges (\cref{sec:method}): the objective must act through the few best-matching patches.
As for the test images, 38\% of the test expressions are on COCO images that also appear in Visual Genome.
Removing them from the test sets, or from training, leaves the mean essentially unchanged.
Nor does grounding depend on Visual Genome itself.
Everyday captions from Flickr \cite{flickr30k} also teach it, only a few points lower, while single-domain flower descriptions \cite{flowers,reed} do not (\cref{sec:supp-ris}).
What the model needs is captions of varied scenes.

\paragraph{What the maps show.}
Because any text is a query, a multi-word phrase is grounded as a whole (\cref{fig:grounding}).
\emph{A person wearing a hat} finds the cyclists, the surfer and the woman on the motorcycle, \emph{a white dog} finds the dogs, and \emph{the building} finds the theatre facade.
Each map is normalized per image, so even an absent phrase marks its closest region, and \emph{the building} lands on the surfer when there is no building in sight.
On long RefCOCOg expressions, the map finds the object the expression names, from a pizza to a tie (\cref{fig:refcocog}, top).
The typical failure is an expression that singles out one of several instances by clothing or position, where the map covers all of them (\cref{fig:refcocog}, bottom).
The map also marks objects that an expression mentions only as context.
Both failures are what one expects from comparing each patch on its own with a single query prototype.
\Cref{sec:supp-ris} shows twelve more examples, and shows that the same queries also retrieve images across a dataset.

\subsection{Localizing named concepts}
\label{sec:broden}

If each word is grounded on its own, querying the model with a concept name should localize that concept, with no selection among candidate maps.
Broden \cite{netdissect} provides masks for objects, parts, materials and colors, and we follow the evaluation protocol of CE-FAM \cite{cefam}.
We compare against CE-FAM, CLIP-Dissect \cite{clipdissect} and WWW \cite{www}, three methods that explain an image classifier with CLIP.
Each of them selects the best-scoring map from several candidates per concept, and CE-FAM also learns from the Broden concept list.
\our{} is queried with the concept name alone and evaluated on its single map.
Our main metric is NRA, the area under the IoU curve as more of the highest-scoring pixels are kept, normalized so that a random map scores 0 and the ground-truth mask scores 1.
We also report Hit Rate, the fraction of concepts with NRA above 0.5, and the energy-based pointing game (EPG) \cite{pointinggame}.

\begin{table}[t]
\centering\small\setlength{\tabcolsep}{4pt}
\caption{\textbf{Concept localization on Broden}, averaged over the four concept types.
The baselines explain an ImageNet ViT-B/16 classifier with CLIP and select among several maps per concept (numbers from \cite{cefam}).
CE-FAM (VG) is trained by us on our backbone.}
\label{tab:broden}
\begin{tabular}{llccc}
\toprule
Method & Backbone & EPG & NRA & Hit Rate \\
\midrule
CLIP-Dissect \cite{clipdissect} & ViT-B/16 & 0.047 & 0.105 & 0.013 \\
WWW \cite{www} & ViT-B/16 & 0.076 & 0.232 & 0.017 \\
CE-FAM \cite{cefam} & ViT-B/16 & \textbf{0.138} & 0.273 & 0.193 \\
CE-FAM (VG) \cite{cefam} & DINOv2 ViT-L & 0.102 & 0.193 & 0.125 \\
\rowcolor{gray!15}\our{} & DINOv2 ViT-L & 0.102 & \textbf{0.409} & \textbf{0.403} \\
\bottomrule
\end{tabular}
\end{table}

With a single map and no selection, \our{} localizes named concepts more completely than any baseline (\cref{tab:broden,fig:broden_retrieval}).
It raises NRA from 0.273 to 0.409 and more than doubles the Hit Rate.
CE-FAM keeps a higher EPG, which rewards concentrating activation inside the mask even when only a small part of the mask is covered, and which is why the CE-FAM authors treat NRA as the main measure.
Trained on Visual Genome with our backbone, CE-FAM performs worse, so the gains do not come from the backbone or the training data alone.

\subsection{Words as the concepts of a classifier}
\label{sec:cub}

Can the words serve as the concepts of an interpretable classifier?
We build a concept bottleneck for CUB-200 \cite{cub}, a benchmark of 200 bird species.
Its concepts are the 370 bird-attribute phrases of Label-free CBM \cite{lfcbm}, such as \emph{hooked beak}.
Each image becomes a vector of concept scores, one per phrase, and a sparse linear head predicts the species from this vector.
Every decision is therefore a weighted sum of named concepts, and each concept comes with its own map.

\paragraph{Building the bottleneck.}
\Cref{tab:cub} (upper block) adds one step per row.
The Visual Genome model has never been taught what a \emph{hooked beak} looks like, and a linear probe on its scores reaches only 6.9\%.
We therefore distill CLIP's image-phrase scores into the model on CUB training images.
Only the grounding function and the appended block are trained, and no class labels are used.
Before distillation, we drop the phrases that CLIP itself scores low on CUB images, which leaves 339.
A linear probe on the distilled scores reaches 71.1\%.
As in Label-free CBM, we then keep only the phrases whose distilled scores correlate with CLIP's on validation images.
This Pearson filter leaves 231 concepts, and a sparse elastic-net head on them reaches 76.3\% (details in \cref{sec:supp-cub}).
We call this model \emph{sequential}, because its concepts are frozen before the head is fit.
No class label can therefore reach a concept.
Fine-tuning the concepts jointly with the head raises the accuracy to 84.4\%.
Class labels then leak into the concepts, however, so their names may no longer describe what they encode \cite{zarlenga}.
We therefore report this \emph{joint} model only as an upper bound.

\begin{table}[t]
\centering\small\setlength{\tabcolsep}{3pt}
\caption{\textbf{Concept bottlenecks on CUB-200} (top-1, \%).
Upper block: each row adds one step to the row above.
The sequential model (highlighted) is our main result, and the joint model (last row) is an upper bound.
Middle block: SALF-CBM \cite{salfcbm} as reported, and as reimplemented by us with our head.
Concepts is the number of phrases in the bottleneck.}
\label{tab:cub}
\begin{tabular}{llcc}
\toprule
Model & Backbone & Concepts & Top-1 \\
\midrule
VG model, linear probe & DINOv2 & 370 & 6.9 \\
\quad + CLIP distillation & DINOv2 & 339 & 71.1 \\
\rowcolor{gray!15}\quad + Pearson filter, sparse head & DINOv2 & 231 & 76.3 \\
\quad + joint fine-tuning & DINOv2 & 231 & 84.4 \\
\midrule
SALF-CBM, reported & ResNet-18$^\ddagger$ & 370 & 74.4 \\
SALF-CBM, ours & ResNet-18$^\ddagger$ & 370 & 73.6 \\
SALF-CBM, ours & DINOv2 & 370 & 66.9 \\
\midrule
Label-free CBM \cite{lfcbm} & ResNet-18$^\ddagger$ & -- & 74.3 \\
MCPNet \cite{mcpnet} & ResNet-50 & -- & 80.2 \\
\bottomrule
\multicolumn{4}{l}{\footnotesize $^\ddagger$pre-trained on CUB with class labels.}
\end{tabular}
\end{table}

\begin{figure}[t]
\centering
\begin{tikzpicture}
\begin{axis}[
  name=val, width=0.62\linewidth, height=3.6cm, scale only axis=false,
  ybar, bar width=9pt, bar shift=0pt,
  ymin=0.5, ymax=0.72, ytick={0.5,0.6,0.7},
  symbolic x coords={VG,Distilled,Shuffled,CLIP}, xtick={VG,Distilled,Shuffled,CLIP},
  xticklabels={VG\\model, CUB\\distilled, Shuffled\\names, CLIP},
  xticklabel style={font=\scriptsize, align=center},
  yticklabel style={font=\scriptsize, /pgf/number format/fixed, /pgf/number format/precision=1},
  ylabel={AUROC}, ylabel style={font=\scriptsize}, ylabel shift=-3pt,
  xlabel={(a) Validity}, xlabel style={font=\footnotesize, at={(axis description cs:0.5,-0.40)}, anchor=north},
  axis lines*=left, ymajorgrids, grid style={black!12},
  enlarge x limits=0.18,
  nodes near coords, nodes near coords style={font=\tiny, /pgf/number format/fixed, /pgf/number format/precision=3},
]
\addplot[fill=cSeries1, draw=none] coordinates {(VG,0.522) (Distilled,0.666)};
\addplot[fill=cReference, draw=none] coordinates {(Shuffled,0.519) (CLIP,0.678)};
\end{axis}
\begin{axis}[
  at={(val.east)}, anchor=west, xshift=0.95cm,
  width=0.50\linewidth, height=3.6cm,
  ybar, bar width=9pt,
  ymin=0, ymax=0.38, ytick={0,0.1,0.2,0.3},
  symbolic x coords={RefCOCOg,CUB}, xtick=data,
  xticklabels={RefCOCOg\\query map, CUB\\classifier},
  xticklabel style={font=\scriptsize, align=center},
  yticklabel style={font=\scriptsize, /pgf/number format/fixed, /pgf/number format/precision=1},
  ylabel={Ranked $-$ random AUC}, ylabel style={font=\scriptsize}, ylabel shift=-3pt,
  xlabel={(b) Dependence}, xlabel style={font=\footnotesize, at={(axis description cs:0.5,-0.40)}, anchor=north},
  axis lines*=left, ymajorgrids, grid style={black!12},
  enlarge x limits=0.35,
  legend style={font=\scriptsize, draw=none, fill=none, at={(0.5,1.02)}, anchor=south, legend columns=2, /tikz/every even column/.append style={column sep=6pt}},
  legend image code/.code={\draw[#1, draw=none] (0cm,-0.08cm) rectangle (0.22cm,0.12cm);},
]
\addplot[fill=cSeries1, draw=none, error bars/.cd, y dir=both, y explicit, error bar style={black!70}]
  coordinates {(RefCOCOg,0.048) += (0,0.007) -= (0,0.008) (CUB,0.325) += (0,0.017) -= (0,0.016)};
\addplot[fill=cSeries2, draw=none, error bars/.cd, y dir=both, y explicit, error bar style={black!70}]
  coordinates {(RefCOCOg,0.010) += (0,0.003) -= (0,0.004) (CUB,0.080) += (0,0.009) -= (0,0.008)};
\legend{Deletion, Insertion}
\end{axis}
\end{tikzpicture}
\caption{\textbf{Valid concept scores and faithful maps.}
(a) AUROC against CUB attribute labels (0.5 is chance, references in gray).
(b) Area between the deletion or insertion curves of ranked and random patch orders, with 95\% intervals, for RefCOCOg query maps and CUB predictions.}
\label{fig:faith}
\end{figure}
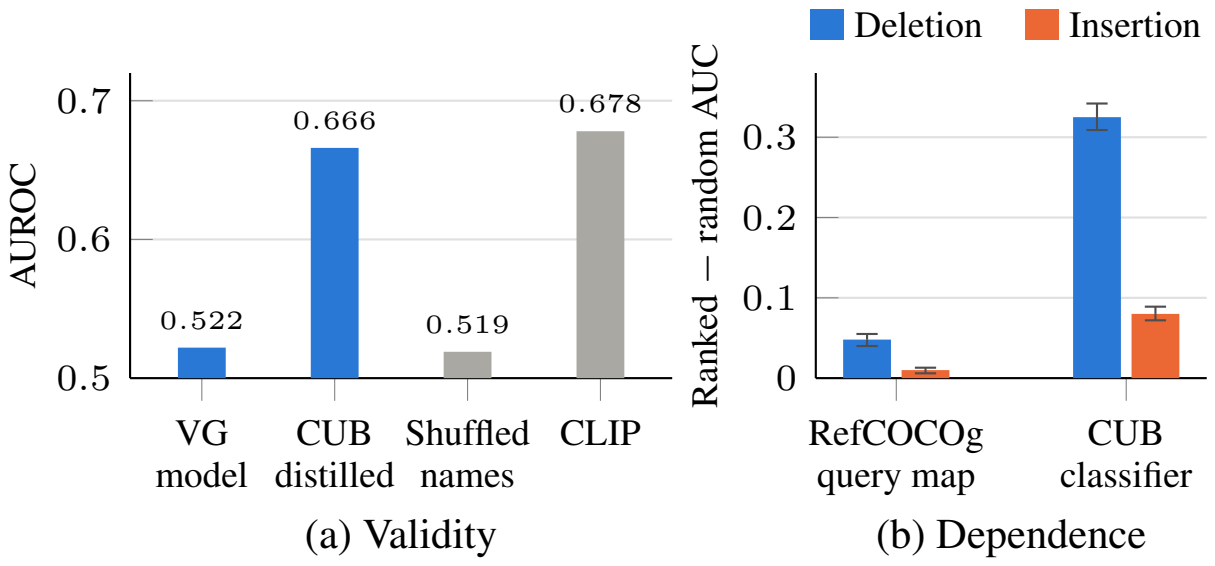

\paragraph{Comparison with a spatial concept bottleneck.}
The closest spatial alternative is SALF-CBM \cite{salfcbm}.
It trains a convolutional bottleneck against CLIP scores of image regions.
Only its inference code is public, so we reimplemented its training.
Our reimplementation matches the reported accuracy on its own backbone, 73.6\% against 74.4\% (\cref{tab:cub}, middle block).
On our DINOv2 backbone, with the same 370 phrases and the same head, SALF-CBM reaches 66.9\%.
Our sequential model is 9.4 points more accurate.
It also uses fewer concepts, 45 per class on average against 58, with both heads refit on training and validation images.
Part of the gap may come from the appended block, which \our{} trains during distillation while SALF-CBM keeps its backbone frozen by design.
The gap shrinks for sparser heads and closes at about 15 concepts per class (\cref{sec:supp-cub}).

\paragraph{Other baselines.}
\our{} is also ahead of Label-free CBM \cite{lfcbm}, although its backbone was trained on CUB labels and ours was not.
MCPNet \cite{mcpnet}, a prototype network trained with class labels, lies between our sequential and joint models.
Its accuracy comes with prototypes that are not named, whereas every concept of \our{} is a phrase with its own map.

\paragraph{Are the concept scores valid?}
A named concept explains a decision only if two conditions hold.
Its score must reflect what its name describes, and the classifier must rely on the regions its map highlights.
We test the two conditions separately (\cref{fig:faith}).
To assess validity, we turn each of CUB's 312 annotated attributes into a phrase, for example \emph{has\_bill\_shape::hooked} into \emph{hooked bill}.
For each phrase, AUROC measures how well its score separates images with the attribute from images without it.
After distillation, the scores track the labels almost as well as those of CLIP, their teacher (0.666 against 0.678).
They are far above a control with shuffled phrase names (0.519), while the model before distillation is near chance (0.522).
The absolute level is modest for every model, CLIP included, because CUB's per-image attribute labels are noisy \cite{cbm}.

\paragraph{Does the classifier use the highlighted regions?}
For dependence, we rank the image patches by the explanation of the prediction.
We then delete the top-ranked patches, or insert them into a blank image, and compare with a random order \cite{rise}.
On CUB, the prediction changes much faster with the ranked order than with the random one.
The same holds for RefCOCOg query maps, with a smaller margin (protocol in \cref{sec:supp-cub}).

\section{Conclusion}
\label{sec:concl}

We asked whether a prototype could simply be a word, and \our{} suggests that it can.
Each word in its vocabulary comes with its own map, so the model can say what it sees, show where it sees it, and answer queries phrased in any text.
It learns all of this from ordinary captions, without boxes, masks or a hand-picked list of concepts.
Giving up dense supervision costs less than one might expect.
The same maps that explain the model's predictions ground referring expressions as well as a model trained with point labels, and they localize named concepts better than explanation methods built on CLIP.
On the CUB-200 bird dataset, the same words also serve as the concepts of a classifier, whose explanations hold up when we test them.
The broader lesson is that ordinary captions already carry much of the signal needed for grounding.
In our model, scoring each word by the few patches that match it best was enough to turn that signal into maps.
Interpretability can then live in the representation itself, with the same words serving as its units and as its explanation.

\paragraph{Limitations.}
\our{} reads a referring expression as a bag of concepts led by its head noun (\cref{sec:supp-ris}).
It therefore cannot single out one of several instances or resolve relations between objects, and its maps find objects rather than their parts.
In absolute terms, its zero-shot masks remain far less accurate than those of segmenters trained with masks.
Because each map is normalized per image, the map alone cannot tell that a queried concept is absent.
Fine-grained concepts such as bird attributes become usable only after distillation from CLIP, and the vocabulary inherits the biases of the CLIP text encoder and of the caption corpus.
Finally, each configuration was trained once, so our confidence intervals reflect test-set sampling, not training variance.
Grounding instances, relations and object parts are the natural next steps.

\section*{LLM Usage Statement}
We used Claude Code (Anthropic), an LLM-based coding assistant, during this project to support code development for training, evaluation, baseline reimplementation (SALF-CBM), retraining and evaluation of SaG and CTRL-O with their authors' code and checkpoints, statistical analysis, figure generation, and cluster job execution and monitoring.
The authors designed all experiments, reviewed the code, and verified every reported number against the logged outputs.
The same tool was also used to assist with editing the paper's wording and drafting figure captions.
All claims, results, and citations were verified by the authors, who take full responsibility for the content.
No part of the proposed method relies on an LLM.
The 370 CUB concept phrases are taken from the released list of Label-free CBM~\cite{lfcbm}, which was originally generated by its authors using GPT-3.
The 312 CUB attribute phrases were constructed from the attribute names by a fixed rule.

\section*{Acknowledgement}

The research of J. Tabor was supported by the National Science Centre (Poland), grant no. 2023/49/B/ST6/01137. The research of M. Śmieja was supported by the National Science Centre (Poland), grant no. 2023/50/E/ST6/00169. Some experiments were performed on servers purchased with funds from the flagship project entitled “Artificial Intelligence Computing Center Core Facility” from the DigiWorld Priority Research Area within the Excellence Initiative – Research University program at Jagiellonian University in Krakow. We gratefully acknowledge Polish high-performance computing infrastructure PLGrid (HPC Center: ACK Cyfronet AGH) for providing computer facilities and support within computational grants no. PLG/2026/019850 and no. PLG/2026/019483.

{
    \small
    \bibliographystyle{ieeenat_fullname}
    \bibliography{refs}
}

\appendix
\renewcommand{\topfraction}{0.9}
\renewcommand{\dbltopfraction}{0.9}
\renewcommand{\textfraction}{0.07}
\renewcommand{\floatpagefraction}{0.8}
\renewcommand{\dblfloatpagefraction}{0.8}
\setcounter{topnumber}{3}
\setcounter{dbltopnumber}{2}

\section*{Appendix}
This appendix follows the structure of the paper.
\Cref{sec:supp-related} extends the related work of \cref{sec:related}.
\Cref{sec:supp-ris} complements the referring segmentation results of \cref{sec:ris}.
\Cref{sec:supp-broden} adds Broden examples to \cref{sec:broden}, and \cref{sec:supp-cub} complements the CUB-200 results of \cref{sec:cub}.
\Cref{sec:supp-ablations} ablates the training objective and analyzes the learned prototypes.
\paragraph{CLIP weights.}
Throughout the paper, we use open\_clip's standard-GELU build of the OpenAI CLIP weights for the training vocabulary, the queries and the concepts.
Its embeddings differ slightly from those of the original QuickGELU model.

\section{Extended related work}
\label{sec:supp-related}

\Cref{sec:related} explains how \our{} differs from each line of work.
This section describes the individual methods in more detail and adds further related work.

\paragraph{Grounding referring expressions without masks.}
Referring expression segmentation is usually trained with dense masks, and weakly supervised methods differ in how they replace them.
TSEG \cite{strudel2022weaklysupervisedsegmentationreferringexpressions} scores patch-text similarities, and TRIS \cite{liu2023referringimagesegmentationusing} separates matching from non-matching expressions.
Shatter and Gather \cite{sag} goes a step further and discovers the entities in an image before composing those relevant to a query into a mask.
CTRL-O \cite{ctrlo} builds on object-centric slots \cite{slotattention}, which now scale to real images \cite{dinosaur}, and with its added point supervision it is the strongest published model under the zero-shot protocol we follow.
Training-free methods avoid training altogether and let CLIP choose among mask proposals from a separate segmenter \cite{yu2023zeroshotreferringimagesegmentation}.

\paragraph{Aligning text with patch features.}
CLIP \cite{clip} aligns images and captions globally, and open-vocabulary segmenters extend this alignment to pixels, either by grouping tokens under text supervision \cite{groupvit} or by reading dense labels out of CLIP's features \cite{maskclip}.
PACL \cite{mukhoti2022openvocabularysemanticsegmentation} and Talk2DINO \cite{barsellotti2025talking} are the closest to our architecture, because both connect CLIP text to the patches of a frozen self-supervised encoder.
PACL trains an alignment between these patches, including those of a DINO model, and CLIP caption embeddings.
Talk2DINO learns a small map from CLIP text embeddings into the patch space of a frozen DINOv2, much like our grounding function.
dino.txt \cite{jose2024dinov2meetstextunified} goes further and trains a CLIP-like text encoder against DINOv2 features.
At the level of single tokens, FILIP \cite{filip} scores each caption token by its best-matching image patch inside a contrastive objective, which is the $k{=}1$ case of our pooling, and SPARC \cite{sparc} learns a grouping of image patches for every caption token.
All of these are evaluated on open-vocabulary semantic segmentation rather than on referring expressions.
Because our objective has no contrastive negatives, it needs another guard against collapsing onto frequent words.
We use Sinkhorn--Knopp balancing \cite{swav,dinov2} and KoLeo repulsion \cite{koleo}, two of several regularizers that self-supervised methods use against representation collapse \cite{msn,ibot,vicreg,lejepa}.

\paragraph{Prototype networks.}
ProtoPNet \cite{protopnet} and its successors give spatial ``this looks like that'' reasoning, and later work moves their prototypes closer to concepts.
MCPNet \cite{mcpnet} learns multi-level concept prototypes without concept labels and classifies from their distribution, the view of recognition closest in spirit to ours.
PRISM \cite{prism} brings in language during training to align part prototypes with human-understandable concepts.

\paragraph{Concept bottlenecks.}
Spatial concept bottlenecks differ in how they attach a map to each concept.
SALF-CBM \cite{salfcbm} trains a convolutional bottleneck against CLIP scores of visually prompted image regions, DOT-CBM \cite{dotcbm} aligns patches with concepts by optimal transport, and object-centric concept bottlenecks \cite{ocb} compute concepts for each detected object.
We compare with SALF-CBM, the closest of them, on the same backbone in \cref{sec:cub}.
Concept surrogates \cite{explainr} explain CLIP through concepts derived from captions, the same source as our vocabulary, but without localizing them.
How the bottleneck is trained matters as well.
When the concept layer is trained jointly with the classifier, class information can leak into the concept scores \cite{zarlenga}, which is why our main CUB model is a sequential bottleneck.

\paragraph{Localizing named attributes and testing explanations.}
Attribute prototype networks \cite{xu2021attributeprototypenetworkzeroshot} learn one prototype per annotated attribute for zero-shot learning, and check on CUB whether the attention map of an attribute falls on the corresponding bird part.
Whether an explanation reflects what a model actually uses is usually tested in two ways, by pointing at annotated evidence \cite{pointinggame} or by deleting and inserting the highlighted regions \cite{rise}.
We use the energy-based pointing game on Broden (\cref{sec:broden}) and deletion and insertion on CUB and RefCOCOg (\cref{sec:cub}).

\section{Zero-shot referring segmentation}
\label{sec:supp-ris}

\paragraph{Our protocol.}
Maps are computed at 672\,px with ImageNet normalization, rescaled to $[0,1]$ per image and thresholded.
We evaluate the thresholds $\{0.3,0.4,0.5,0.6,0.7\}$ on every split and use $0.6$, the best on RefCOCO val, everywhere.
It is also the best value on four of the other six splits.
On the two testB splits, 0.5 is better by at most 0.3 points, and choosing the threshold per split would raise the 7-split mean by less than 0.1.
RefCOCOg uses the Google split (9,536 val expressions).
In the figures of this section, the thresholded map is shown in yellow and, where available, the ground-truth mask is outlined in green.

\paragraph{Baselines.}
CTRL-O is scored per expression with slot 0 of its released $\mathcal T{+}\mathcal P$ checkpoint (mask $>0.5$).
SaG is retrained with the authors' code separately on each benchmark, from its training expressions only, with no masks and no Visual Genome data, using its ImageNet-pretrained ViT-S/16 and BERT encoders.
It is scored with its default inference, which weights the slot maps by the cross-modal attention ($A_{\mathrm{fuse}}\cdot A_{\mathrm{slot}}$), at threshold $0.5$.
Its single-slot variant scores lower on every split (RefCOCO val 17.8, RefCOCOg val 15.1).
For the RefCOCO and RefCOCO+ test splits, we use its final checkpoints.

\paragraph{Published numbers.}
The numbers reported for SaG and CTRL-O come from other protocols, so we re-evaluate both.
SaG averages IoU per image at 384\,px \cite{sag}, while we average per expression, for CTRL-O as for \our{}.
SaG's reported fine-tuned model is also pretrained on Visual Genome before fine-tuning on each benchmark.
We train it on the benchmark's expressions only, so our numbers are lower and not comparable to the reported ones.
SaG also reports a model pretrained on Visual Genome and not fine-tuned, the setting closest to ours (21.8 on RefCOCO val under its protocol).
The authors' code provides training configurations only for the individual benchmarks, so we could not train this variant and evaluate it under our protocol.

\paragraph{Threshold of the baselines.}
\Cref{tab:ris} scores both baselines at 0.5, the threshold of their own protocols.
\Cref{tab:basethr} chooses their threshold on RefCOCO val in the same way as for \our{}.
For SaG, the best value is 0.6 and gains 0.1 points, so \cref{tab:ris} is unchanged.
For CTRL-O, the best value in the grid is 0.3, which raises RefCOCO val from 22.1 to 25.5.
CTRL-O's mask is a slot probability normalized across its seven slots, so its scale differs from that of our min-max normalized maps, and 0.5 is its natural cut.

\begin{table}[!htb]
\centering\small\setlength{\tabcolsep}{5pt}
\caption{\textbf{Mask threshold of the baselines} on RefCOCO val (mIoU, \%). \Cref{tab:ris} uses 0.5.}
\label{tab:basethr}
\begin{tabular}{lccccc}
\toprule
Threshold & 0.3 & 0.4 & 0.5 & 0.6 & 0.7 \\
\midrule
SaG & 17.6 & 18.9 & 19.9 & \textbf{20.0} & 18.6 \\
CTRL-O & \textbf{25.5} & 24.6 & 22.1 & 18.2 & 13.2 \\
\bottomrule
\end{tabular}
\end{table}

\paragraph{Confidence intervals.}
\Cref{tab:ci} gives the 95\% bootstrap intervals behind \cref{tab:ris}.
They resample whole images, because the expressions of one image are not independent, and each paired difference is computed on the same resampled images for both methods.

\paragraph{Map resolution.}
Because the backbone is a vision transformer, maps can be computed at a higher resolution than the 224\,px used in training by interpolating the positional embeddings.
\Cref{tab:resolution} shows that mIoU rises up to 672\,px and dips slightly at 896\,px, so we use 672\,px throughout.

\begin{table}[!htb]
\centering\small\setlength{\tabcolsep}{5pt}
\caption{\textbf{Test-time resolution} (mIoU, \%, mean over the RefCOCO, RefCOCO+ and RefCOCOg val splits).
The model is trained at 224\,px, and its maps are computed at larger inputs by interpolating the positional embeddings.
Accuracy rises up to 672\,px, which we use throughout.}
\label{tab:resolution}
\begin{tabular}{lccccc}
\toprule
Resolution (px) & 224 & 448 & 518 & \cellcolor{gray!15}672 & 896 \\
\midrule
mIoU & 20.3 & 21.8 & 21.8 & \cellcolor{gray!15}\textbf{21.9} & 21.7 \\
\bottomrule
\end{tabular}
\end{table}

\paragraph{Image overlap with Visual Genome.}
About half of Visual Genome's images come from COCO, and all RefCOCO splits are built from COCO train2014.
\Cref{tab:overlap} counts, per split, the test images that also occur in Visual Genome.
They make up 37.7--38.7\% of every split, which is the base rate of COCO images in Visual Genome rather than a split-specific leak.

\begin{table}[!htb]
\centering\footnotesize\setlength{\tabcolsep}{3pt}
\caption{\textbf{Test images shared with Visual Genome.}
For each split, the number of expressions, the test images that also occur in Visual Genome, and the expressions left after removing them.
About 38\% of every split overlaps, which is the base rate of COCO images in Visual Genome.}
\label{tab:overlap}
\begin{tabular}{lrcr}
\toprule
Split & Expressions & Images in VG & Clean expr. \\
\midrule
RefCOCO val & 10,834 & 574 / 1,500 (38.3\%) & 6,709 \\
RefCOCO testA & 5,657 & 283 / 750 (37.7\%) & 3,521 \\
RefCOCO testB & 5,095 & 286 / 750 (38.1\%) & 3,168 \\
RefCOCO+ val & 10,758 & 574 / 1,500 (38.3\%) & 6,644 \\
RefCOCO+ testA & 5,726 & 283 / 750 (37.7\%) & 3,533 \\
RefCOCO+ testB & 4,889 & 286 / 750 (38.1\%) & 3,070 \\
RefCOCOg val & 9,536 & 1,801 / 4,650 (38.7\%) & 5,831 \\
\bottomrule
\end{tabular}
\end{table}

Evaluating only the remaining expressions gives the per-split results in \cref{tab:overlapfree}, where \our{} keeps its mean of 22.3 and stays level with CTRL-O.
Retraining \our{} without the 2,761 overlapping Visual Genome images (2.5\% of the training set) gives a 7-split mean of 22.1, within 0.3 of the original on every split, on both the full and the overlap-free test sets.

\begin{table}[!htb]
\centering\small\setlength{\tabcolsep}{2.2pt}
\caption{\textbf{Overlap-free test sets} (mIoU, \%).
Only expressions on images absent from Visual Genome are kept.
SaG trains on the benchmarks' own training splits, whose images are disjoint from the test images, and CTRL-O trains on Visual Genome and COCO images.
\our{} keeps its mean of 22.3 and stays level with CTRL-O, so the overlap does not explain its accuracy.}
\label{tab:overlapfree}
\begin{tabular}{lcccccccc}
\toprule
& \multicolumn{3}{c}{RefCOCO} & \multicolumn{3}{c}{RefCOCO+} & Gref & \\
\cmidrule(lr){2-4}\cmidrule(lr){5-7}
& val & tA & tB & val & tA & tB & val & mean \\
\midrule
\rowcolor{gray!15}\our{} & 22.1 & 23.2 & 22.1 & 21.7 & 22.9 & 22.0 & 21.9 & 22.3 \\
CTRL-O & 22.0 & 23.5 & 22.0 & 20.9 & 22.7 & 20.1 & 24.1 & 22.2 \\
SaG & -- & -- & -- & -- & -- & -- & -- & 20.1 \\
\bottomrule
\end{tabular}
\end{table}

\paragraph{Other training captions.}
\Cref{tab:source} gives per-split results for models trained with the same configuration on Flickr30k and Flickr8k captions and on Flowers-102 descriptions.
Flickr images have exactly five captions, so drawing $m{=}5$ captions per step takes all of them and the target never changes.
Drawing fewer captions restores the resampling and improves every split.
The paired gain of $m{=}1$ over $m{=}5$ is $+0.2$ to $+1.5$, with every interval at or above zero.
With $m{=}1$ the targets are also smaller, so the two effects are not separated.
Each row is a single training run.

\begin{table}[!htb]
\centering\small\setlength{\tabcolsep}{2.2pt}
\caption{\textbf{Training captions other than Visual Genome} (mIoU, \%).
$m$ is the number of captions drawn per image and step, and the threshold is chosen on RefCOCO val for each row (0.6 for VG and 0.5 otherwise).
Flickr captions also teach grounding, best when the drawn caption changes at every step ($m{=}1$), while single-domain flower descriptions do not.}
\label{tab:source}
\begin{tabular}{lcccccccc}
\toprule
& \multicolumn{3}{c}{RefCOCO} & \multicolumn{3}{c}{RefCOCO+} & Gref & \\
\cmidrule(lr){2-4}\cmidrule(lr){5-7}
Captions & val & tA & tB & val & tA & tB & val & mean \\
\midrule
\rowcolor{gray!15}VG, $m{=}5$ & 22.2 & 22.9 & 21.8 & 21.8 & 22.5 & 21.8 & 21.6 & 22.1 \\
Flickr, $m{=}1$ & 19.4 & 21.7 & 17.9 & 18.9 & 21.1 & 17.9 & 18.0 & 19.3 \\
Flickr, $m{=}2$ & 19.2 & 21.6 & 17.6 & 18.6 & 21.0 & 17.5 & 17.7 & 19.0 \\
Flickr, $m{=}5$ & 18.4 & 20.2 & 17.7 & 18.0 & 19.7 & 17.6 & 17.0 & 18.4 \\
Flowers, $m{=}5$ & 11.9 & 12.3 & 12.5 & 12.0 & 12.3 & 12.6 & 11.9 & 12.2 \\
\bottomrule
\end{tabular}
\end{table}

\paragraph{What the query grounds.}
We rewrite every expression in three ways, shuffling its words, keeping only its nouns, or deleting its spatial words (\emph{left}, \emph{right}, \emph{behind}, \dots), and measure the paired change in IoU (\cref{tab:perturb}).
Keeping only the nouns helps on all three datasets, and removing the spatial words never hurts, so the query behaves as a bag of concepts led by the head noun.
Word order matters only slightly, most on the long RefCOCOg expressions, and this sensitivity comes from the CLIP text encoder.

\begin{table}[!htb]
\centering\small\setlength{\tabcolsep}{3pt}
\caption{\textbf{Rewriting the referring expressions} (paired change in mIoU, points, val splits).
95\% intervals are given where computed, and RefCOCO+ bans location words at annotation time.
Keeping only the nouns or removing the spatial words does not hurt, so the query acts as a bag of concepts led by its head noun.}
\label{tab:perturb}
\begin{tabular}{lccc}
\toprule
Rewrite & RefCOCO & RefCOCO+ & RefCOCOg \\
\midrule
Words shuffled & $-$0.8 & $-$0.7 & $-$1.9 \\
& {\footnotesize[$-$0.9, $-$0.7]} & & {\footnotesize[$-$2.0, $-$1.7]} \\
Nouns only & +0.4 & +0.5 & +0.4 \\
Spatial words removed & +0.5 & +0.1 & 0.0 \\
\bottomrule
\end{tabular}
\end{table}

\paragraph{Expression length.}
\Cref{tab:length} splits RefCOCOg val by expression length and compares \our{} with CTRL-O and SaG.
The accuracy of \our{} falls with length faster than theirs, which is consistent with its lower score on RefCOCOg, whose expressions are the longest.

\begin{table}[!htb]
\centering\small\setlength{\tabcolsep}{5pt}
\caption{\textbf{Accuracy by expression length} on RefCOCOg val (mIoU, \%, non-overlapping buckets of $n$ expressions).
95\% CIs for \our{} are $\pm$0.6--0.8.
\our{} is ahead of SaG on short expressions, and its gap to CTRL-O widens with length.}
\label{tab:length}
\begin{tabular}{lc>{\columncolor{gray!15}}ccc}
\toprule
Words & $n$ & \our{} & CTRL-O & SaG \\
\midrule
1--6 & 3,347 & 24.4 & 26.4 & 22.4 \\
7--8 & 1,956 & 21.3 & 23.2 & 20.1 \\
9--11 & 2,359 & 20.4 & 22.7 & 20.5 \\
12--37 & 1,874 & 18.5 & 21.8 & 20.4 \\
\bottomrule
\end{tabular}
\end{table}

\paragraph{Where the errors come from.}
Pooled over all 52,495 test expressions, two factors account for most errors.
The first is the size of the referent.
mIoU is 12.7 for referents covering less than 5\% of the image, against 22.2 between 5\% and 20\% and 36.2 above 20\%.
The second is relations.
mIoU is 19.7 for expressions with a spatial word and 23.7 without one, while a color word costs less (21.0 against 22.5).
Length matters mostly up to six words, with 25.6 for 1--3 words and 19.1 for 4--6, and changes little after that (17.6 for 7--10 and 18.1 for 11 or more).

\begin{figure}[!t]
\centering
\includegraphics[width=0.49\linewidth]{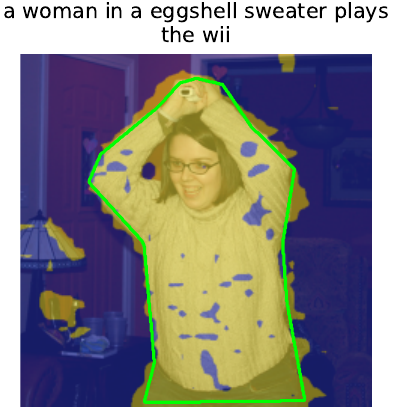}\hfill
\includegraphics[width=0.49\linewidth]{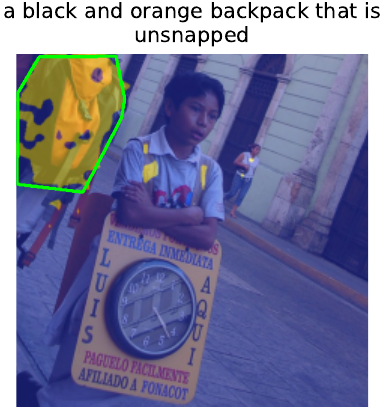}\\[4pt]
\includegraphics[width=0.49\linewidth]{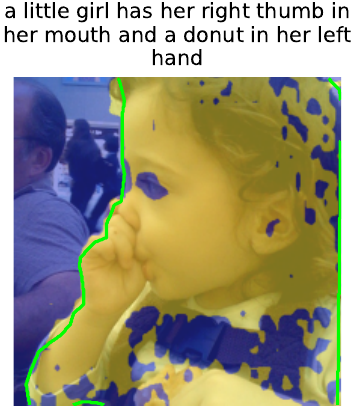}\hfill
\includegraphics[width=0.49\linewidth]{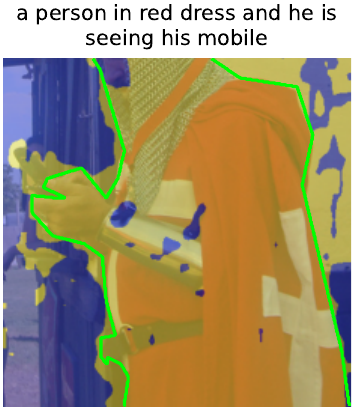}\\[4pt]
\includegraphics[width=0.49\linewidth]{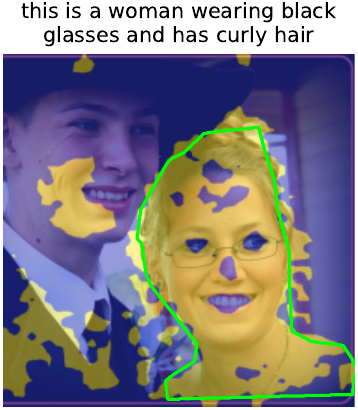}\hfill
\includegraphics[width=0.49\linewidth]{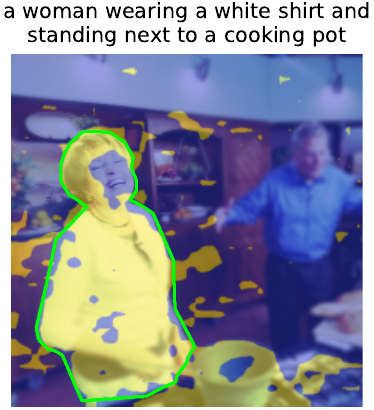}
\caption{\textbf{Long expressions where the map covers the referent} (RefCOCOg val).
The expressions add attributes, actions and gestures to the object they name, and the map covers that object as a whole.}
\label{fig:refcocog_pos}
\end{figure}

\begin{figure}[!t]
\centering
\includegraphics[width=0.49\linewidth]{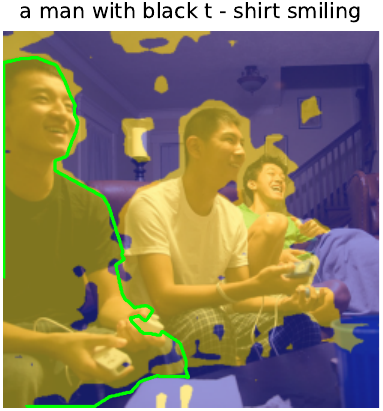}\hfill
\includegraphics[width=0.49\linewidth]{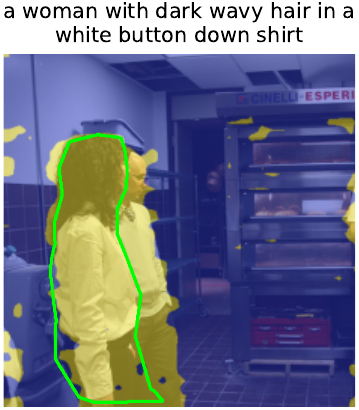}\\[4pt]
\includegraphics[width=0.49\linewidth]{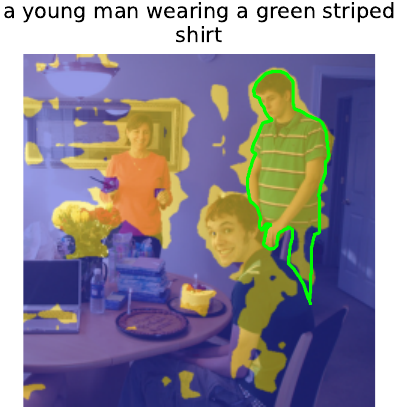}\hfill
\includegraphics[width=0.49\linewidth]{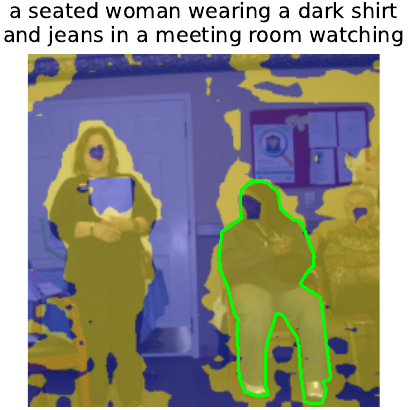}\\[4pt]
\includegraphics[width=0.49\linewidth]{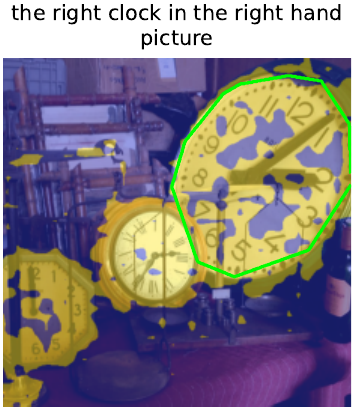}\hfill
\includegraphics[width=0.49\linewidth]{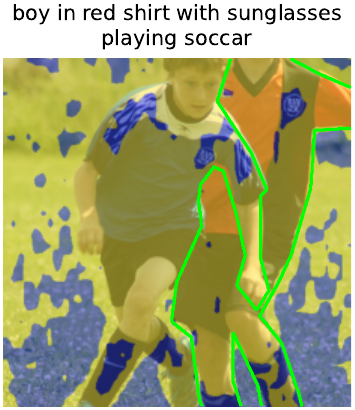}
\caption{\textbf{Long expressions that single out one of several instances} (RefCOCOg val).
The map covers the right kind of object, but every instance of it: attributes such as a shirt color or a pose, and positions such as \emph{right}, do not suppress the other people or clocks.}
\label{fig:refcocog_neg}
\end{figure}

\paragraph{More long expressions.}
\Cref{fig:refcocog_pos,fig:refcocog_neg} extend \cref{fig:refcocog} with twelve more RefCOCOg val expressions of eight or more words, on images that do not occur in Visual Genome.
Where the expression names a single object in the image, the map covers it as a whole, also when the expression adds attributes and actions (\emph{a woman in a eggshell sweater plays the wii}, \emph{a black and orange backpack that is unsnapped}) or names a person by a gesture (\emph{a little girl has her right thumb in her mouth}).
The failures share one pattern.
The map finds the right kind of object, but when the image holds several instances of it, it covers all of them: every man in \emph{a man with black t-shirt smiling}, both women in \emph{a woman with dark wavy hair in a white button down shirt}, and all clocks in \emph{the right clock in the right hand picture}.
Attributes that should single out one instance (a shirt color, a seated pose) and positions (\emph{right}, \emph{top most right}) do not suppress the other instances.
The whole expression is one CLIP text embedding mapped to one query prototype, and each patch is compared with it independently, so a patch of any instance that matches the object word scores high, whatever the rest of the expression says.
In \emph{boy in red shirt with sunglasses playing soccar} [sic] the map spreads over both players and the grass.
Resolving such expressions needs a step that compares instances, which \our{} does not have.

\begin{figure}[!t]
\centering
\includegraphics[width=0.49\linewidth]{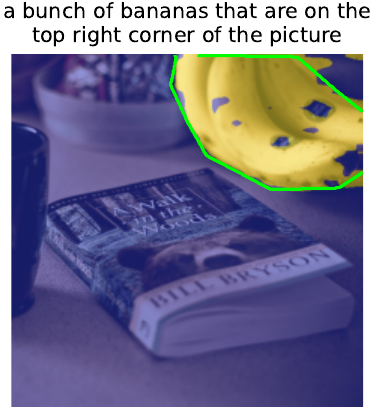}\hfill
\includegraphics[width=0.49\linewidth]{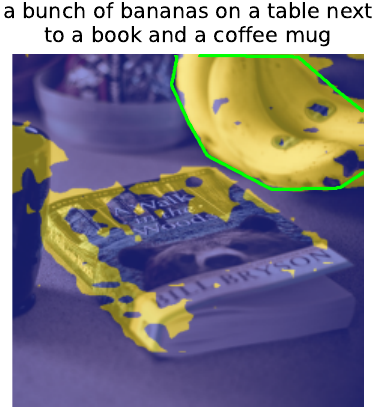}
\caption{\textbf{Two expressions, one referent} (RefCOCOg val).
Both maps mark the bananas.
The positional expression (left) stays on the bunch, while the expression that relates it to other objects (right) also marks the book it names.}
\label{fig:bananas}
\end{figure}

\paragraph{Relations to other objects.}
\Cref{fig:bananas} shows two RefCOCOg expressions for the same bunch of bananas.
Both maps mark the bananas correctly.
The first expression locates the bunch by its position in the picture, and its map stays on the bunch.
The second locates it by other objects, \emph{a book and a coffee mug}, and the model marks the book as well: the one query prototype of the expression also carries the objects it names, and patches of those objects match it too.
The referent is found in both cases, but a relation to other objects adds those objects to the map, which lowers the IoU against the referent's mask.

\begin{figure}[t]
\centering
\includegraphics[width=\linewidth]{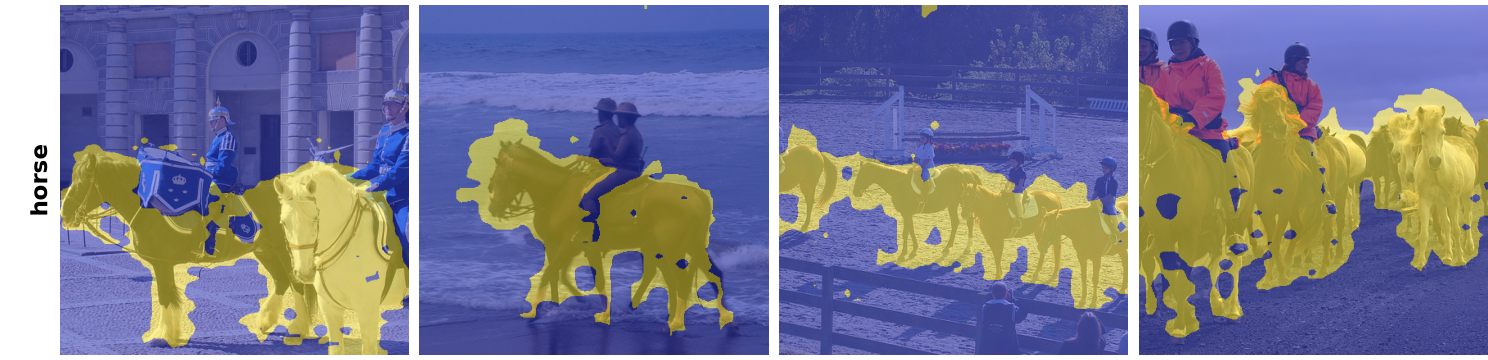}\\[1pt]
\includegraphics[width=\linewidth]{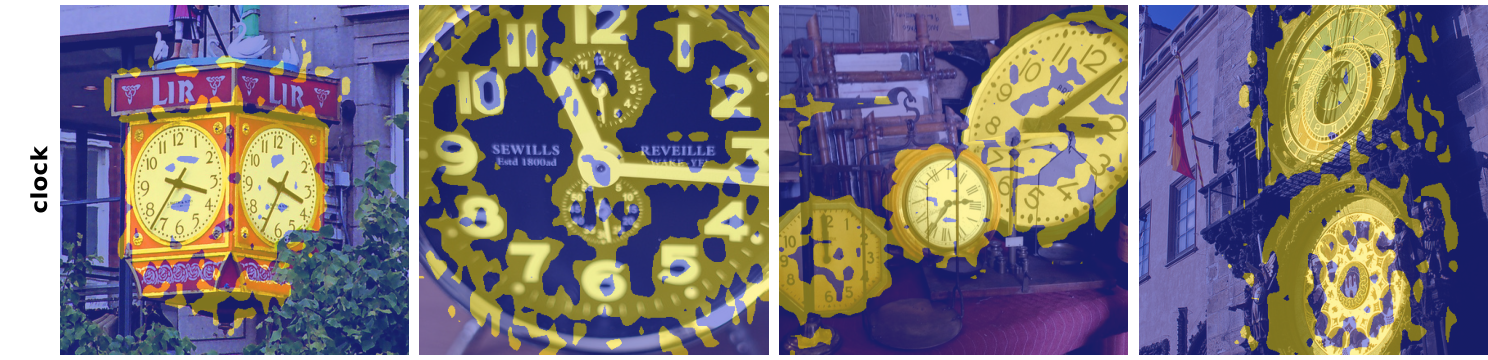}\\[1pt]
\includegraphics[width=\linewidth]{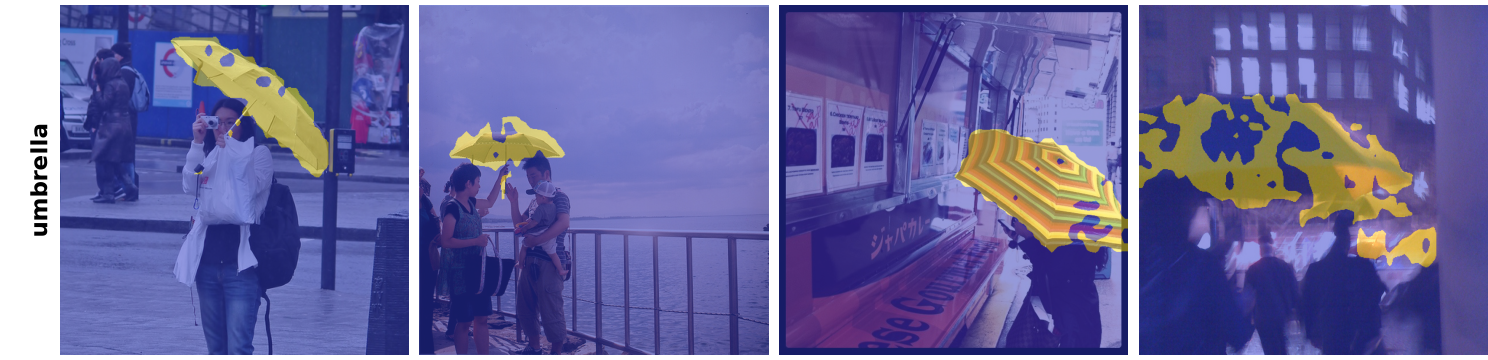}\\[1pt]
\includegraphics[width=\linewidth]{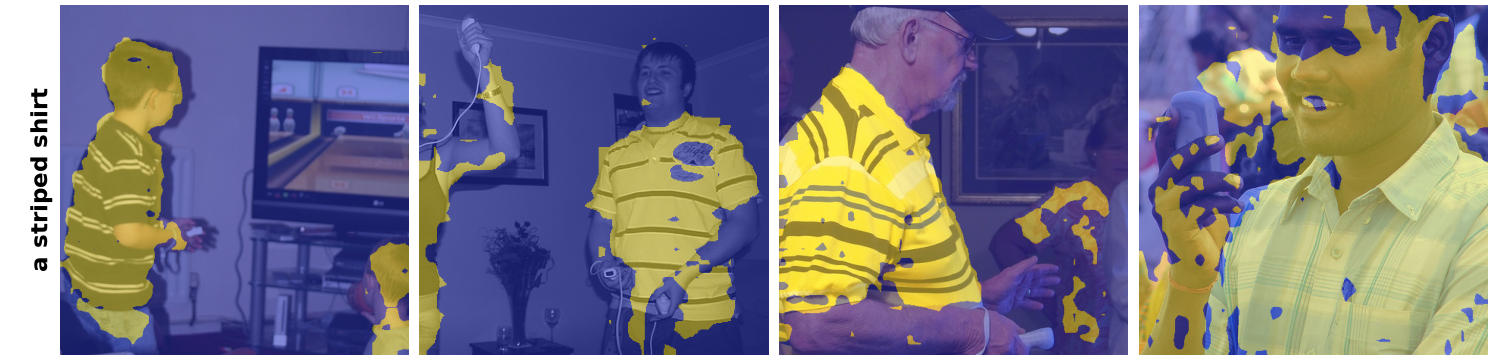}\\[1pt]
\includegraphics[width=\linewidth]{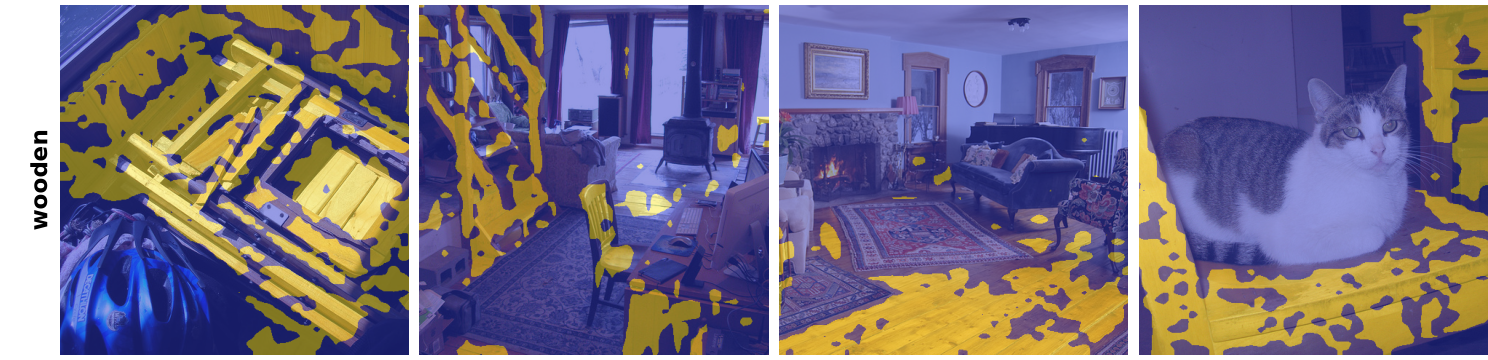}
\caption{\textbf{Retrieving with words and phrases.}
Each row shows the four RefCOCOg val images with the highest score for one query.
Images that also occur in Visual Genome are excluded.}
\label{fig:retrieval}
\end{figure}

\paragraph{Retrieval with words and phrases.}
The interface that grounds referring expressions also retrieves images.
We score every RefCOCOg val image with a query, using the image-level score of \cref{eq:topk}, and keep the four highest-scoring images.
Single words and short phrases retrieve and localize objects, materials and attributed objects across the dataset (\cref{fig:retrieval}).

\begin{table*}[!t]
\centering\small\setlength{\tabcolsep}{6pt}
\caption{\textbf{Confidence intervals for \cref{tab:ris}} (mIoU, \%).
Intervals are 95\% image-level bootstrap intervals, paired differences are computed on the same resampled images, and \sig marks an interval that excludes zero.
SaG numbers on the test splits come from its final checkpoints.
\our{} is significantly ahead of SaG on all seven splits and of CTRL-O on two RefCOCO+ splits, and behind CTRL-O only on RefCOCOg.}
\label{tab:ci}
\begin{tabular}{l>{\columncolor{gray!15}}ccccc}
\toprule
Split & \our{} & CTRL-O & SaG & \our{} $-$ CTRL-O & \our{} $-$ SaG \\
\midrule
RefCOCO val & 22.2 [21.6, 22.7] & 22.1 [21.5, 22.8] & 19.9 [19.4, 20.4] & 0.0 [$-$0.6, 0.6] & +2.3 [1.8, 2.8]\sig \\
RefCOCO testA & 22.9 [22.1, 23.7] & 22.9 [22.0, 23.9] & 20.9 & 0.0 [$-$0.9, 1.0] & +2.1 [1.3, 2.8]\sig \\
RefCOCO testB & 21.8 [21.1, 22.6] & 22.1 [21.2, 23.0] & 19.4 & $-$0.3 [$-$1.0, 0.5] & +2.4 [1.8, 3.1]\sig \\
RefCOCO+ val & 21.8 [21.2, 22.3] & 21.1 [20.5, 21.7] & 19.9 [19.4, 20.4] & +0.7 [0.1, 1.2]\sig & +1.9 [1.3, 2.4]\sig \\
RefCOCO+ testA & 22.5 [21.6, 23.3] & 22.0 [21.1, 22.9] & 20.4 & +0.5 [$-$0.4, 1.4] & +2.1 [1.3, 2.9]\sig \\
RefCOCO+ testB & 21.8 [21.1, 22.5] & 20.4 [19.6, 21.2] & 20.0 & +1.4 [0.6, 2.2]\sig & +1.8 [1.2, 2.5]\sig \\
RefCOCOg val & 21.6 [21.2, 22.0] & 23.9 [23.4, 24.5] & 21.1 [20.6, 21.5] & $-$2.3 [$-$2.9, $-$1.7]\sig & +0.6 [0.1, 1.1]\sig \\
\bottomrule
\end{tabular}
\end{table*}

\section{Localizing named concepts on Broden}
\label{sec:supp-broden}

\begin{figure}[!t]
\centering
\includegraphics[width=\linewidth]{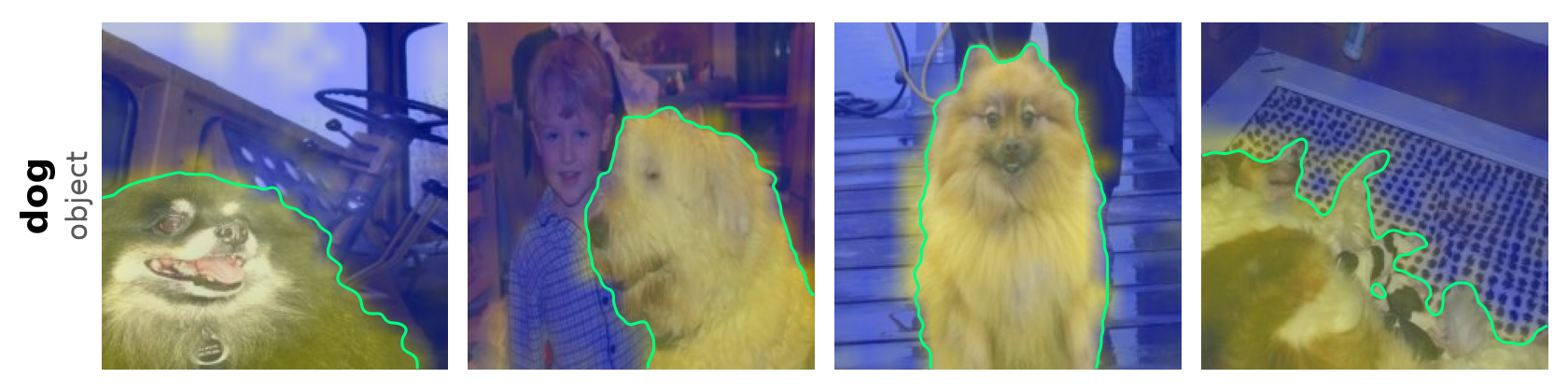}\\[1pt]
\includegraphics[width=\linewidth]{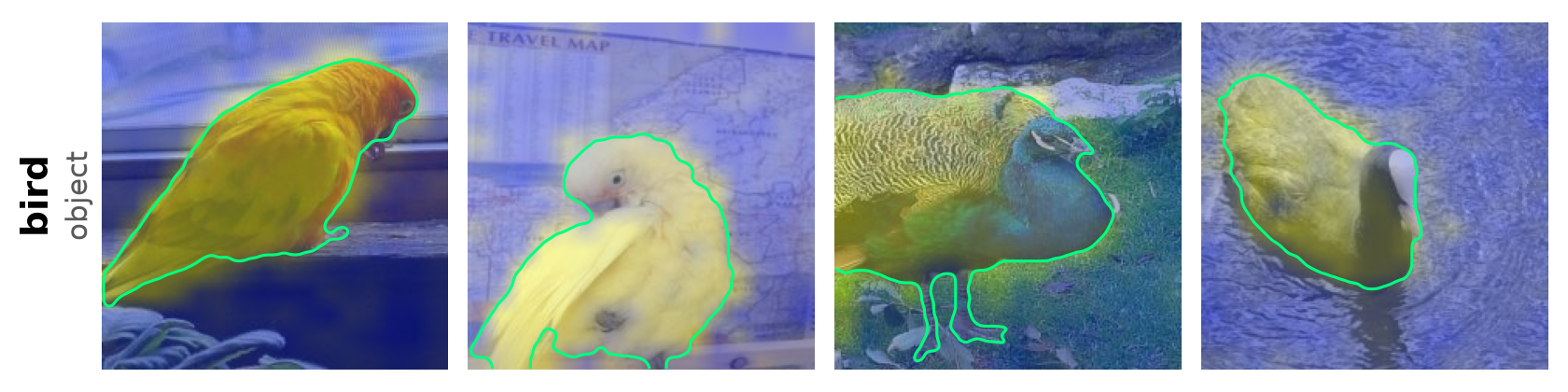}\\[1pt]
\includegraphics[width=\linewidth]{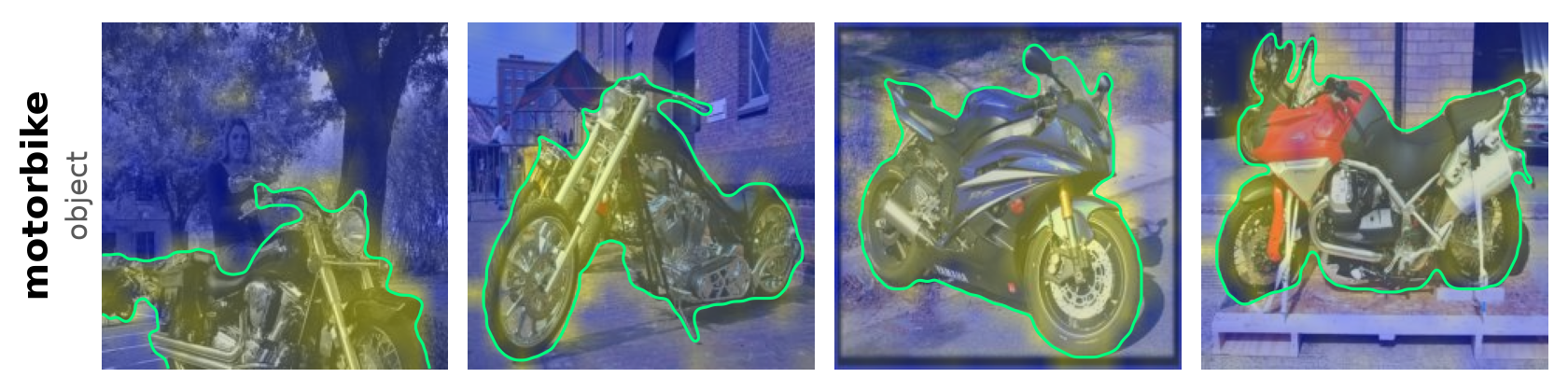}\\[1pt]
\includegraphics[width=\linewidth]{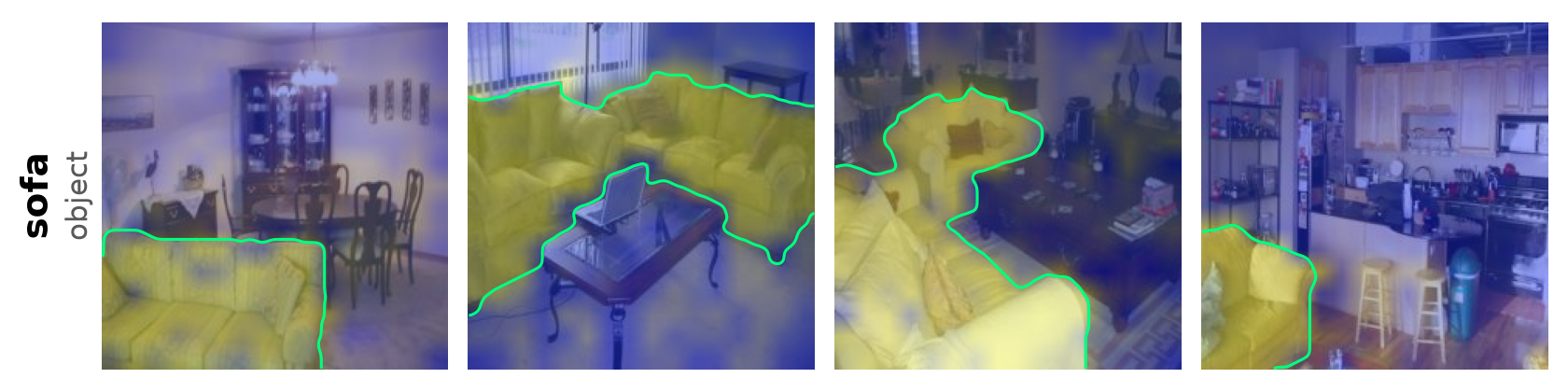}
\caption{\textbf{Objects on Broden}, four concepts with four images each.
Map from low (blue) to high (yellow), ground truth in green.}
\label{fig:broden-objects}
\end{figure}

\begin{figure}[!t]
\centering
\includegraphics[width=\linewidth]{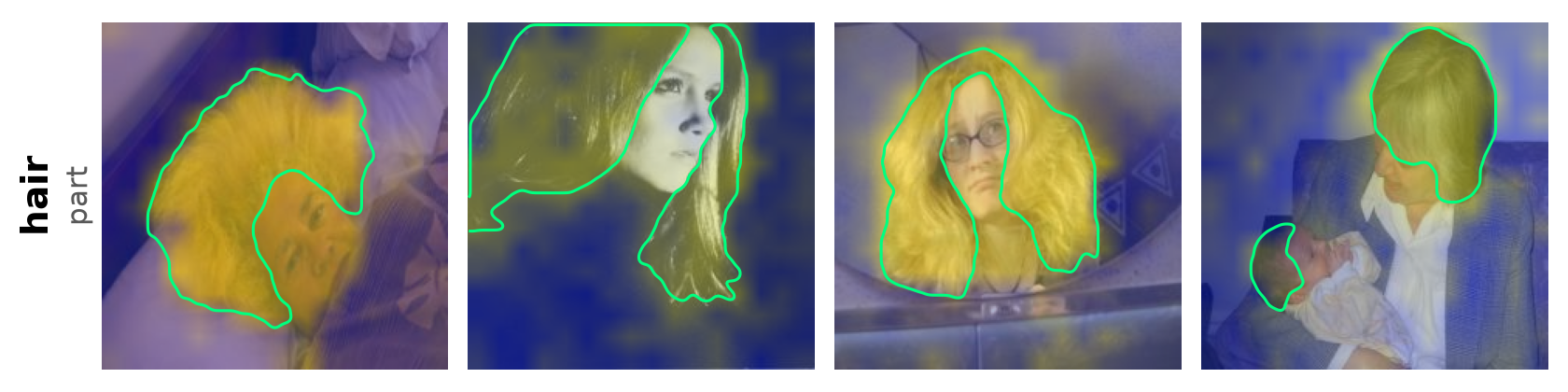}\\[1pt]
\includegraphics[width=\linewidth]{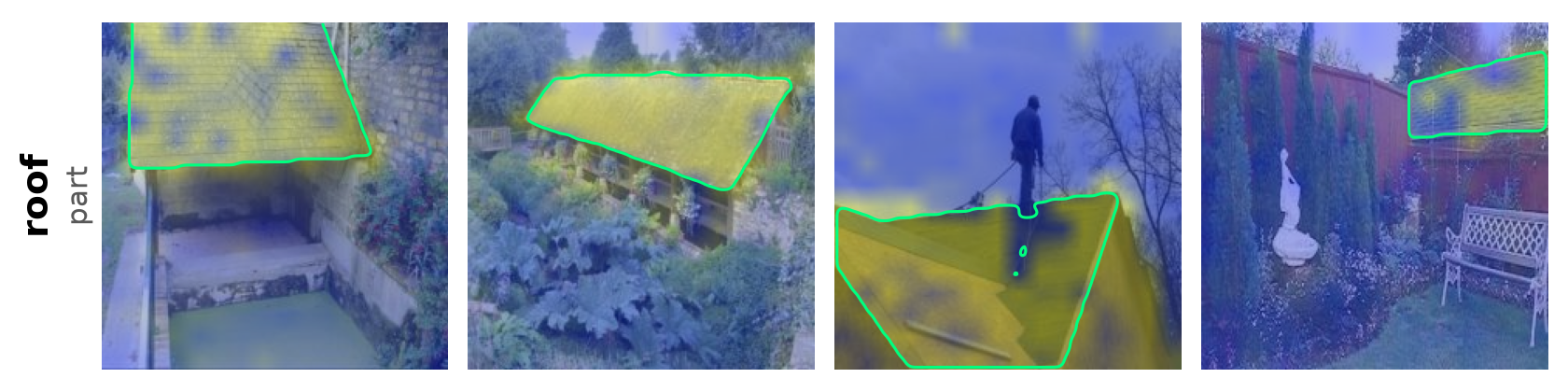}\\[1pt]
\includegraphics[width=\linewidth]{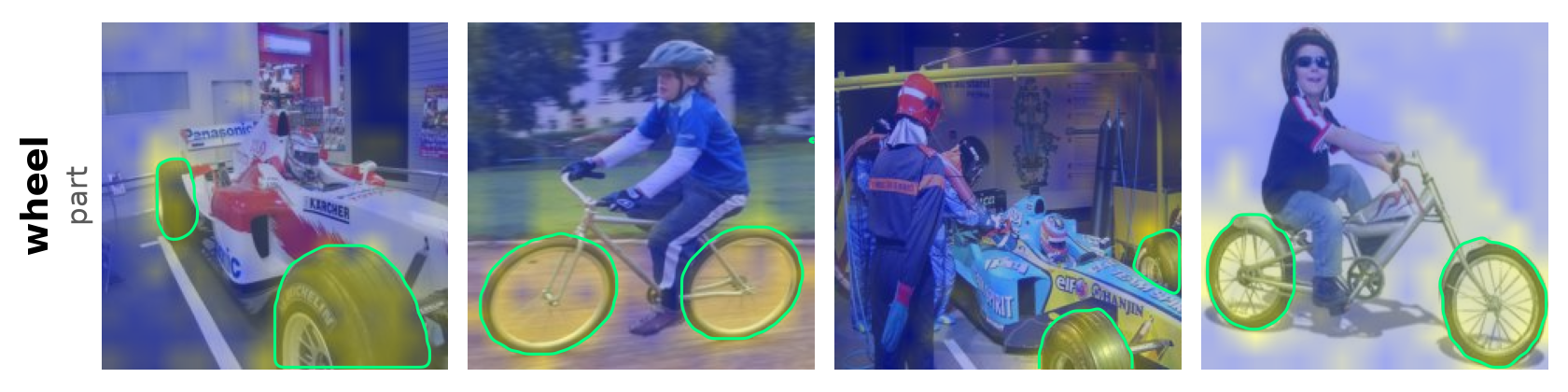}\\[1pt]
\includegraphics[width=\linewidth]{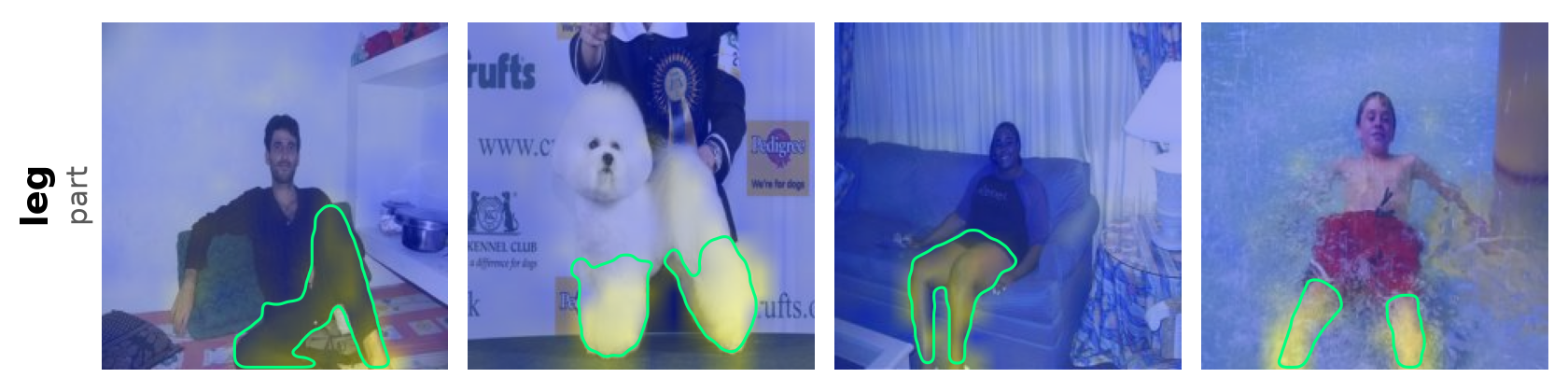}
\caption{\textbf{Parts on Broden}, shown as in \cref{fig:broden-objects}.}
\label{fig:broden-parts}
\end{figure}

\begin{figure}[!t]
\centering
\includegraphics[width=\linewidth]{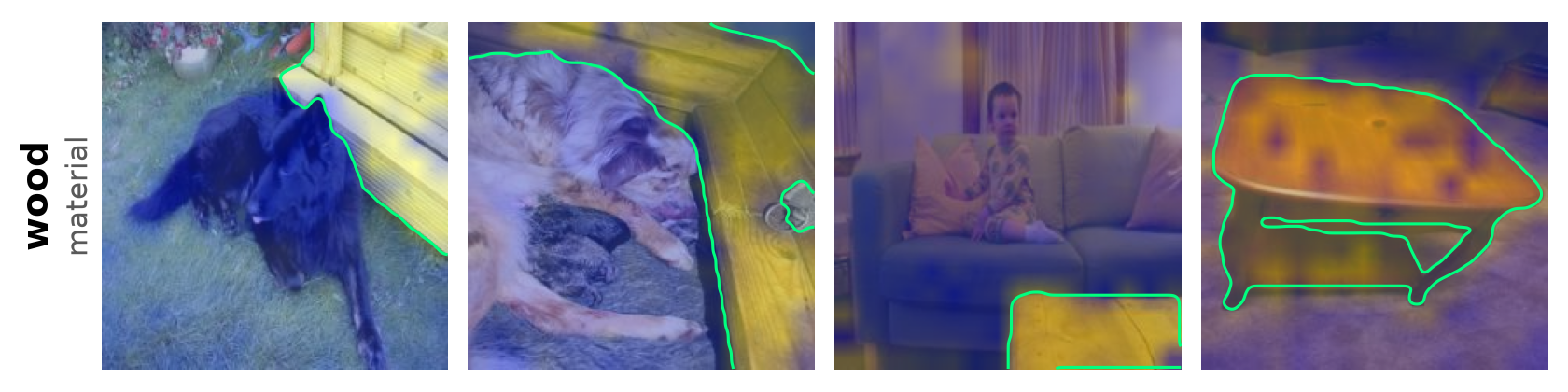}\\[1pt]
\includegraphics[width=\linewidth]{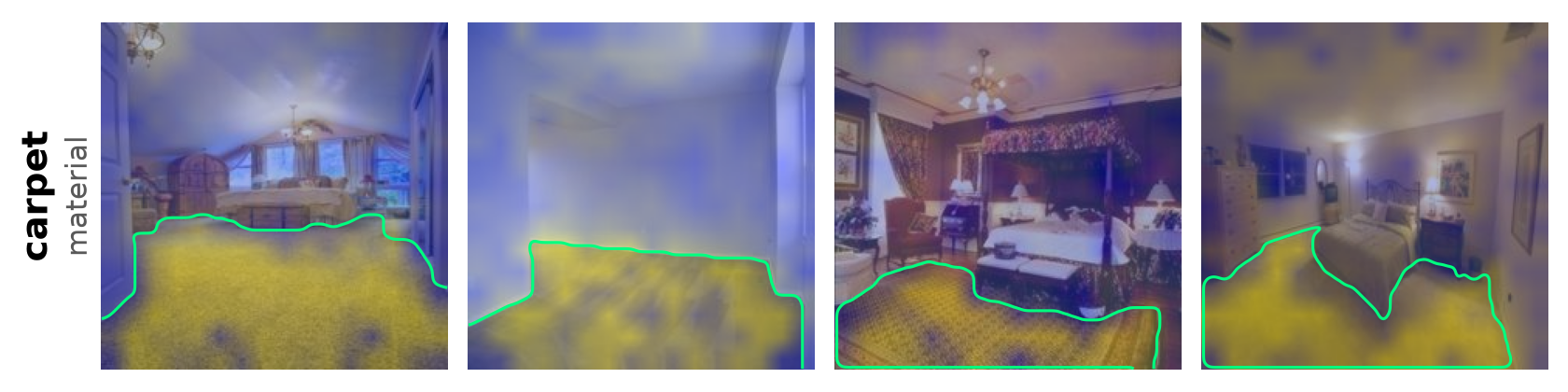}\\[1pt]
\includegraphics[width=\linewidth]{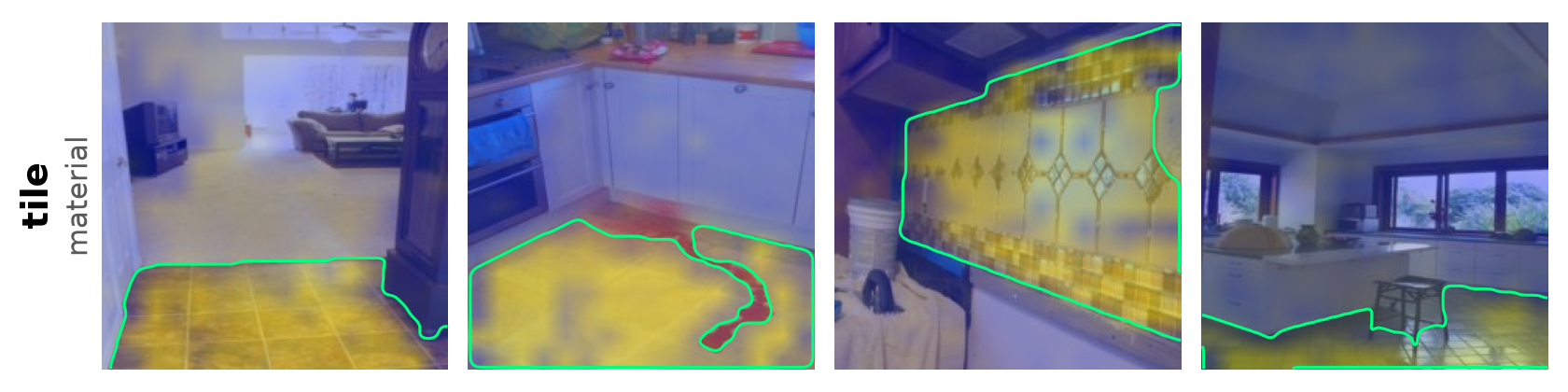}\\[1pt]
\includegraphics[width=\linewidth]{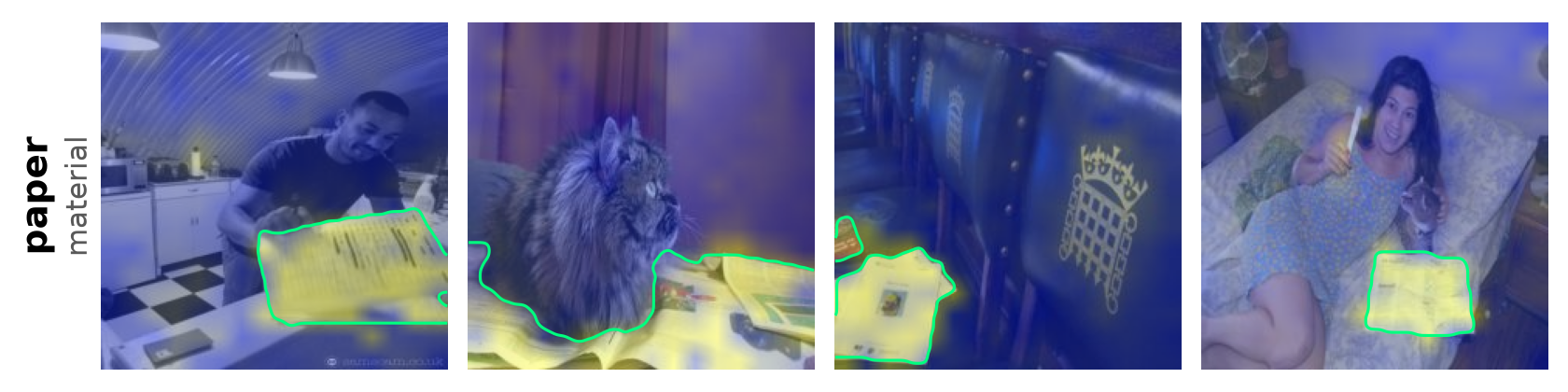}
\caption{\textbf{Materials on Broden}, shown as in \cref{fig:broden-objects}.}
\label{fig:broden-materials}
\end{figure}

\begin{figure}[!t]
\centering
\includegraphics[width=\linewidth]{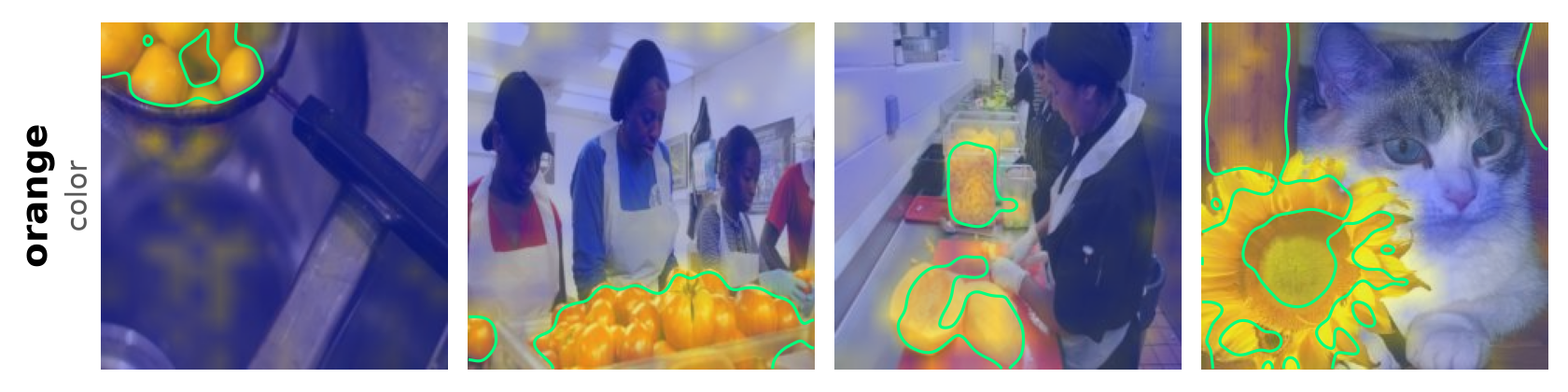}\\[1pt]
\includegraphics[width=\linewidth]{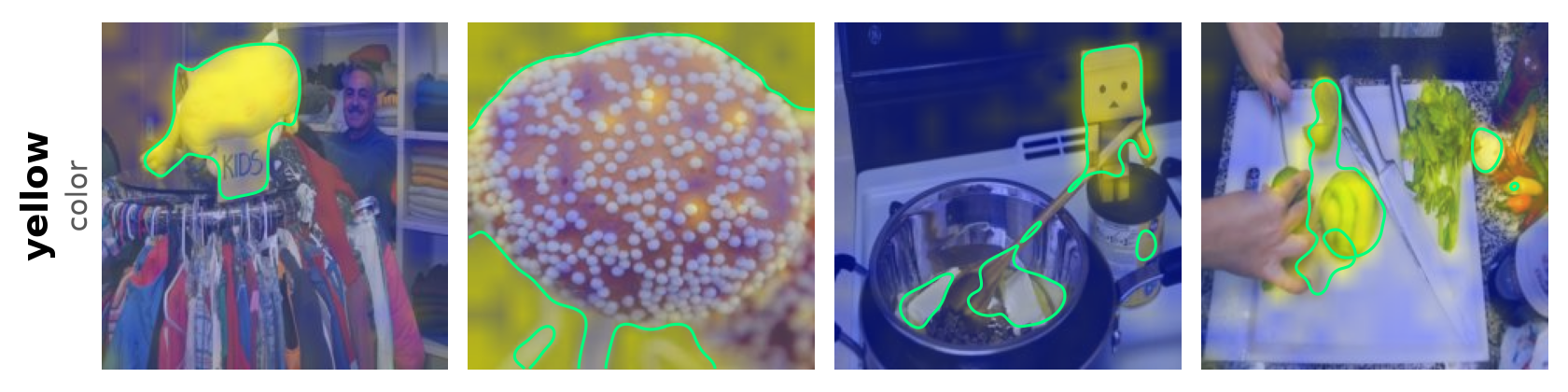}\\[1pt]
\includegraphics[width=\linewidth]{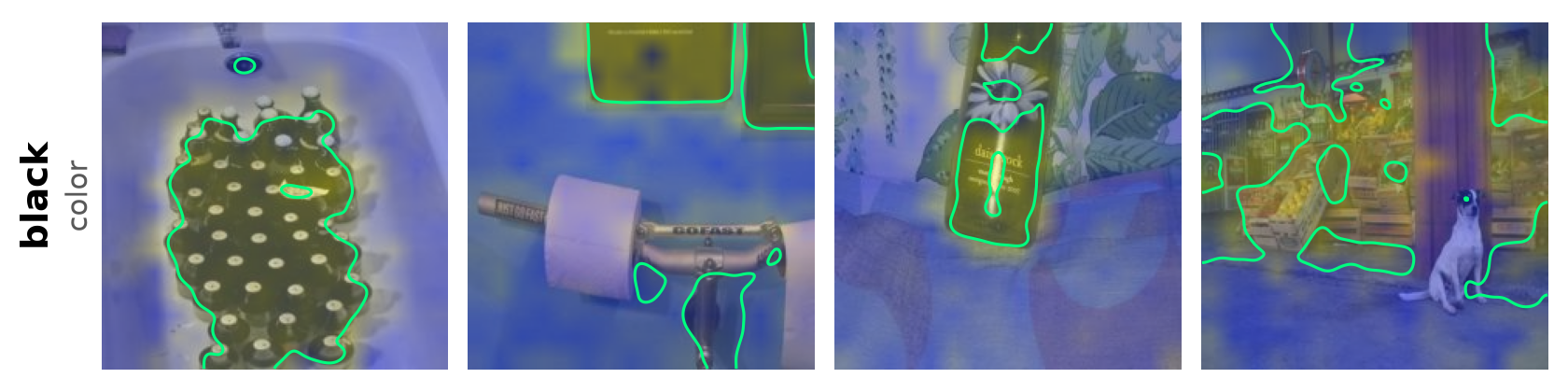}\\[1pt]
\includegraphics[width=\linewidth]{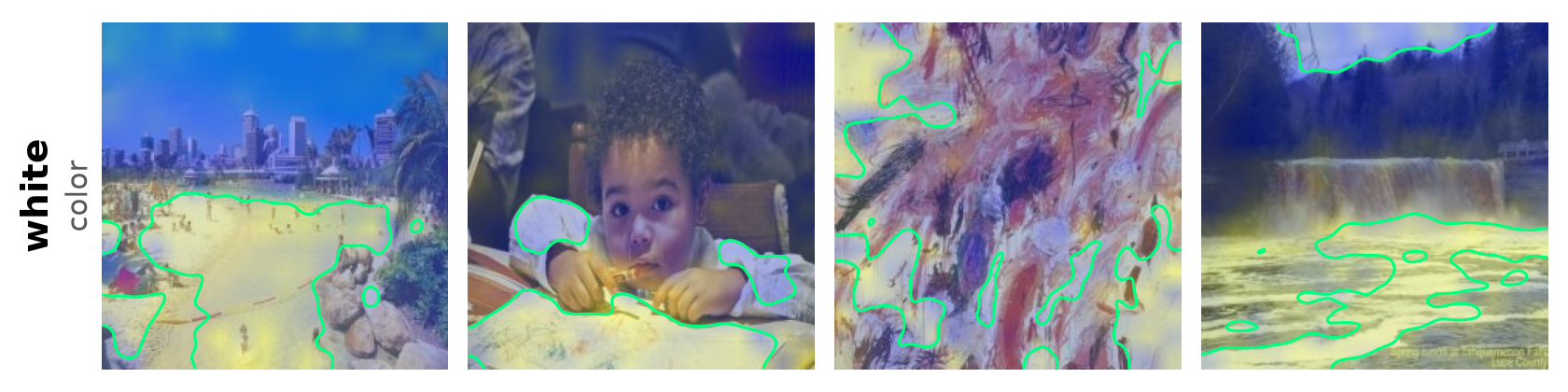}
\caption{\textbf{Colors on Broden}, shown as in \cref{fig:broden-objects}.}
\label{fig:broden-colors}
\end{figure}

\Cref{fig:broden_retrieval} shows one concept of each Broden type.
\Cref{fig:broden-objects,fig:broden-parts,fig:broden-materials,fig:broden-colors} extend it to four concepts per type, with four images per concept.
As there, each map is generated from the concept name alone.
Objects and parts are marked as whole regions.
\emph{Dog} covers the whole animal, \emph{hair} the hair on each head, and \emph{wheel} each wheel of a bicycle or a race car separately.
Materials and colors are marked wherever they occur, such as wooden furniture and walls for \emph{wood}, or the oranges and a sunflower for \emph{orange}.
Their maps are also the most scattered, most visibly for \emph{white}, which spreads over sand, paper and water.

\section{CUB-200 classification}
\label{sec:supp-cub}

\paragraph{Building the concept bottleneck.}
Distillation fine-tunes $g_\phi$ and the appended block, starting from the Visual Genome model, so that the model's concept distribution matches CLIP ViT-B/32 image-phrase similarities on CUB training images.
No class labels are used.
Before distillation, we drop the phrases whose top-5 CLIP similarity over training images is at most 0.25 (370 $\to$ 339).
After it, we drop the phrases whose scores correlate with CLIP's at Pearson $<0.45$ on the 1,000 validation images (339 $\to$ 231).
Distillation runs for 30 epochs.
CUB's train split is divided into 4,994 training and 1,000 validation images (5 per class), and the test split has 5,794 images.

The elastic-net head (saga, $\ell_1$ ratio 0.5, tolerance $10^{-4}$) is fit on the training images for several inverse regularization strengths $C$.
We choose $C$ on validation as the sparsest setting within 2 points of the best (\cref{tab:sparsity}).
The chosen $C{=}0.3$ is then refit on training and validation images together, which gives the 76.3\% of \cref{tab:cub}.
The table also gives the curve of SALF-CBM on the same backbone, which stays below \our{} until both heads keep only about 15 concepts per class.

\begin{table}[!htb]
\centering\small\setlength{\tabcolsep}{2pt}
\caption{\textbf{Accuracy against sparsity on CUB-200} (test top-1, \%).
Each row is an inverse regularization strength $C$ of the elastic-net head, fit on the training images only, and concepts/class is the mean number of concepts with a non-zero weight per class.
\our{} is more accurate than SALF-CBM at every sparsity until both keep about 15 concepts per class.
Heads are fit on the training images only, so they keep fewer concepts than the refit heads of \cref{sec:cub} (45 for \our{}, 58 for SALF-CBM).}
\label{tab:sparsity}
\begin{tabular}{l>{\columncolor{gray!15}}c>{\columncolor{gray!15}}ccc}
\toprule
& \multicolumn{2}{>{\columncolor{gray!15}}c}{\our{} (231 concepts)} & \multicolumn{2}{c}{SALF-CBM (370)} \\
\cmidrule(lr){2-3}\cmidrule(lr){4-5}
$C$ & concepts/class (mean) & top-1 & concepts/class (mean) & top-1 \\
\midrule
1.0 & -- & -- & 96.8 & 66.0 \\
0.3 & 43 & 75.1 & 52.6 & 64.7 \\
0.1 & 30 & 67.8 & 29.4 & 60.1 \\
0.05 & 22 & 58.6 & -- & -- \\
0.03 & 16 & 45.2 & 13.1 & 46.4 \\
0.02 & 11 & 28.4 & -- & -- \\
\bottomrule
\end{tabular}
\end{table}

\paragraph{SALF-CBM reimplementation.}
The comparison with SALF-CBM in \cref{sec:cub} requires training it on our backbone.
The official release \cite{salfcbm} contains an ImageNet ResNet-50 inference model only, so we reimplemented its training from the paper, as follows.
The targets are the CLIP ViT-B/16 (OpenAI weights, QuickGELU) image embeddings of each training and validation image with a red circle (radius 32\,px, width 2) drawn at each point of a $7{\times}7$ grid spanning $[r, 224{-}r]$ on the $224{\times}224$ view, compared with each concept's text embedding.
The backbone feature map is read bilinearly at the same circle centers, so every target supervises the feature cell under its circle.
The bottleneck is a bias-free $1{\times}1$ convolution, trained full-batch with Adam (lr $10^{-3}$, 1,000 steps, best validation step kept) on the cubic cosine similarity of Label-free CBM \cite{lfcbm}, computed across images for every concept and location.
Concept maps are pooled with softmax pooling over the grid, standardized, and passed to the same elastic-net head as \our{} ($C{=}0.3$).
For localization, the maps are upsampled from the circle centers to the patch grid.
On SALF-CBM's own CUB-trained ResNet-18 (resize 256, center crop 224, layer4), the backbone's own classifier gives 76.68\% on our test split (76.70\% reported), and our SALF-CBM gives 73.6\% (74.35\% reported).
\Cref{tab:salf} lists all variants.
Label-free CBM's concept filters keep only 111--156 concepts and lower accuracy, so \cref{tab:cub} uses all 370 concepts, as the SALF-CBM paper does.

\begin{table}[!htb]
\centering\footnotesize\setlength{\tabcolsep}{3pt}
\caption{\textbf{SALF-CBM variants on CUB-200} (test top-1, \%).
Dense and Sparse give the accuracy of a dense linear head and of the elastic-net head, and Zero w.\ the share of zero weights in the elastic-net head.
Our reimplementation reaches 73.6\% on SALF-CBM's own backbone (74.35\% reported), and the concept filters of Label-free CBM lower its accuracy, so we keep all 370 concepts.}
\label{tab:salf}
\begin{tabular}{llcccc}
\toprule
Backbone & Filters & Concepts & Dense & Sparse & Zero w. \\
\midrule
ResNet-18 (CUB) & none & 370 & 71.5 & 73.6 & 88.1\% \\
ResNet-18 (CUB) & LF-CBM & 156 & 70.8 & 73.1 & 79.3\% \\
DINOv2 ViT-L & none & 370 & 66.3 & 66.9 & 84.3\% \\
DINOv2 ViT-L & LF-CBM & 111 & 59.2 & 60.3 & 68.6\% \\
\bottomrule
\end{tabular}
\end{table}

\paragraph{Validity.}
We rewrite each of CUB's 312 attributes as a short phrase (\emph{has\_bill\_shape::hooked} $\to$ \emph{hooked bill}) and query the model with it.
Validity is the AUROC of an attribute's concept score against its per-image labels (certainty $\ge 3$) on the test set, averaged over attributes.
Its controls are the same model with the attribute names shuffled, random directions in CLIP space passed through $g_\phi$, and CLIP itself (\cref{tab:validity}).
The CUB-distilled model reaches 0.666, 0.147 above the shuffled names and within 0.012 of CLIP (0.678).

\begin{table}[!htb]
\centering\small\setlength{\tabcolsep}{5pt}
\caption{\textbf{Validity of the concept scores on CUB-200} (AUROC against per-image attribute labels, averaged over 312 attributes).
The shuffled column scores each attribute with the phrase of another attribute.
After distillation, the scores track the attributes far better than shuffled names and almost as well as CLIP.}
\label{tab:validity}
\begin{tabular}{lcc}
\toprule
Model & Correct & Shuffled \\
\midrule
\our{}, VG model & 0.522 & 0.509 \\
\rowcolor{gray!15}\our{}, CUB-distilled & 0.666 & 0.519 \\
\midrule
CLIP & 0.678 & -- \\
Random dir.\ through $g_\phi$ & 0.515--0.524 & -- \\
\bottomrule
\end{tabular}
\end{table}

\paragraph{Dependence.}
For a random subset of test images, we decompose the logit of the predicted class into per-concept contributions, each a standardized concept score times its head weight.
We rank patches by their total contribution, which sums the concepts' maps weighted by their positive contributions.
We then delete the top 5--75\% of patches, filling them with the mean color, or insert them into a mean-color image, re-encode the image each time, and record the probability of the originally predicted class \cite{rise}.
The same curves with random patch orders give the reference.
\Cref{tab:delins} reports the paired difference in the area under the curve.
For RefCOCOg, we use the query map and IoU instead of the class probability.

\begin{table}[!htb]
\centering\footnotesize\setlength{\tabcolsep}{3pt}
\caption{\textbf{Deletion and insertion} (difference in the area under the curve, with 95\% intervals).
The difference compares contribution-ranked with random patch orders, on IoU for RefCOCOg and on the probability of the predicted class for CUB, and is positive when the ranked patches matter more.
All intervals lie above zero, so the predictions depend on the regions the explanations highlight.}
\label{tab:delins}
\begin{tabular}{lcc}
\toprule
Setting & Deletion & Insertion \\
\midrule
RefCOCOg & 0.048 [0.040, 0.055] & 0.010 [0.006, 0.013] \\
CUB, sequential & 0.325 [0.309, 0.342] & 0.080 [0.072, 0.089] \\
CUB, joint & 0.383 [0.366, 0.400] & 0.159 [0.148, 0.169] \\
\bottomrule
\end{tabular}
\end{table}

\paragraph{Head weights and the joint model.}
Joint fine-tuning trades interpretability for accuracy.
For each class, we compare the five concepts with the largest head weights and the five concepts with the largest average contribution to its predictions on CUB test.
In the sequential model, these sets largely coincide (top-5 Jaccard 0.51, averaged over classes), so the head weights describe what drives the predictions.
In the joint model, they do not (0.05).
Replacing the joint model's concept scores with CLIP's for a growing fraction of concepts keeps accuracy close to 84.4\% until about half are replaced, and ends at 56.1\% when all are replaced.
If the joint concepts still meant what their names say, swapping in CLIP's scores for them would cost little.
The drop suggests that the joint head relies on information its concepts carry beyond their names, which is why we report the joint model only as an upper bound.

\paragraph{Flowers-102 without distillation.}
On CUB, the concepts need distillation from CLIP, because Visual Genome captions rarely describe bird attributes.
Flowers-102 tests the opposite case, a model pretrained on captions of the target domain whose own vocabulary serves as the concept list.
We pretrain \our{} with the configuration of our main model on Reed et al.'s descriptions \cite{reed} of the official train and validation images only (2,040 images, of which 204 are held out to monitor training), so no test image or caption is seen.
The vocabulary is built from the same captions (1,269 words), and the elastic-net head is fit on the concept scores, with no CLIP distillation, curated concept list or class label before the head.
As for CUB, we choose the sparsity on the official validation split and refit on train and validation.
The head then keeps 45.5 concepts per class on average, between 18 and 86 depending on the class, and reaches 98.4\% top-1 on the 6,149 test images of the 102 classes (\cref{tab:flowers}).
Accuracy holds down to about 36 concepts per class and collapses below that.
We report no other method on Flowers.
The result shows that the model's own caption-learned words are enough for a short and accurate rule per class.

\begin{table}[!htb]
\centering\small\setlength{\tabcolsep}{2pt}
\caption{\textbf{Flowers-102 from the model's own vocabulary} (official split, test top-1, \%).
\our{} is pretrained on the captions of the train and validation images only, and its 1,269 caption-learned words are the concepts.
Sparse heads are elastic-net heads at inverse regularization strength $C$, fit on the train images (upper rows) or refit on train and validation at the $C$ chosen on validation (last row).}
\label{tab:flowers}
\begin{tabular}{lcc}
\toprule
Head & Concepts/class (mean) & Top-1 \\
\midrule
Dense linear probe & 1,269 & 96.9 \\
Sparse, $C{=}1.0$ & 308.5 & 97.7 \\
Sparse, $C{=}0.3$ & 105.5 & 97.9 \\
Sparse, $C{=}0.1$ & 36.1 & 97.4 \\
Sparse, $C{=}0.03$ & 6.6 & 59.8 \\
\rowcolor{gray!15}Sparse, $C{=}0.1$, refit on train+val & 45.5 & 98.4 \\
\bottomrule
\end{tabular}
\end{table}

\begin{figure*}[!tp]
\centering
\includegraphics[width=0.73\textwidth]{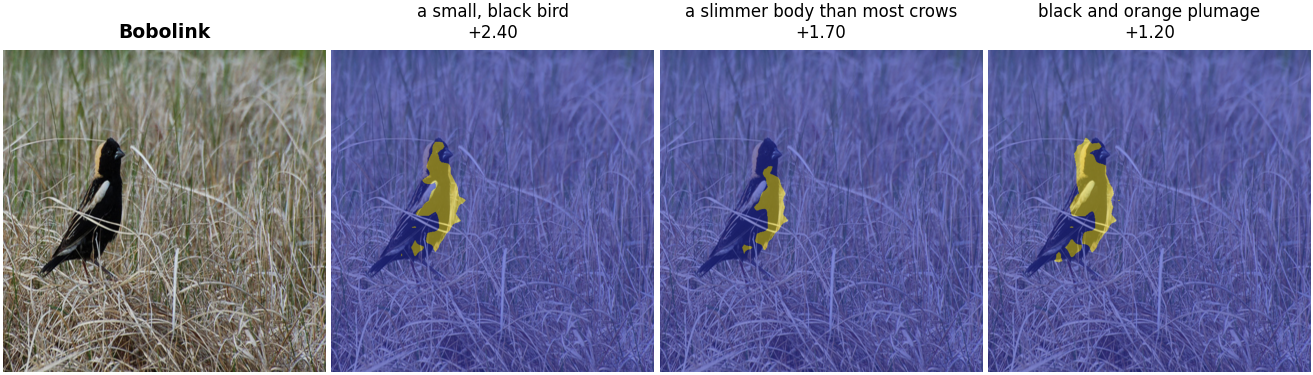}\\[2pt]
\includegraphics[width=0.73\textwidth]{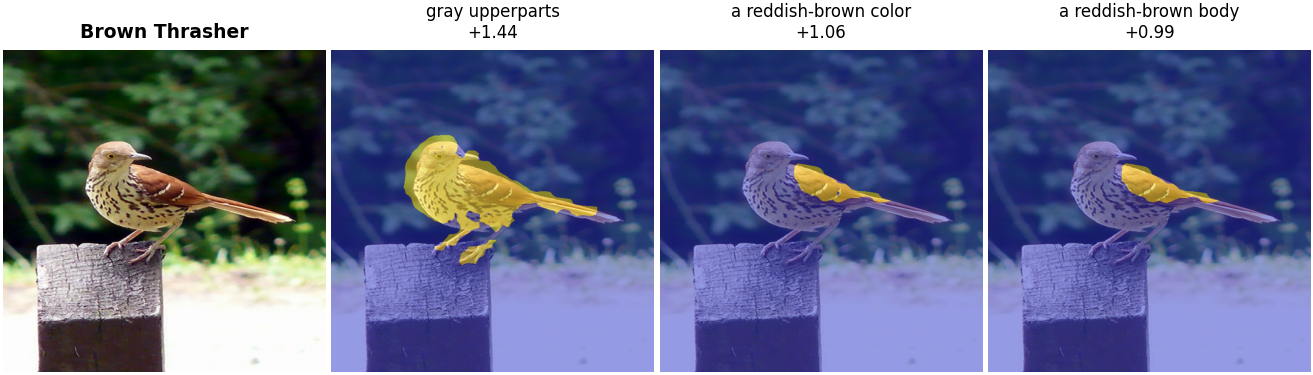}\\[2pt]
\includegraphics[width=0.73\textwidth]{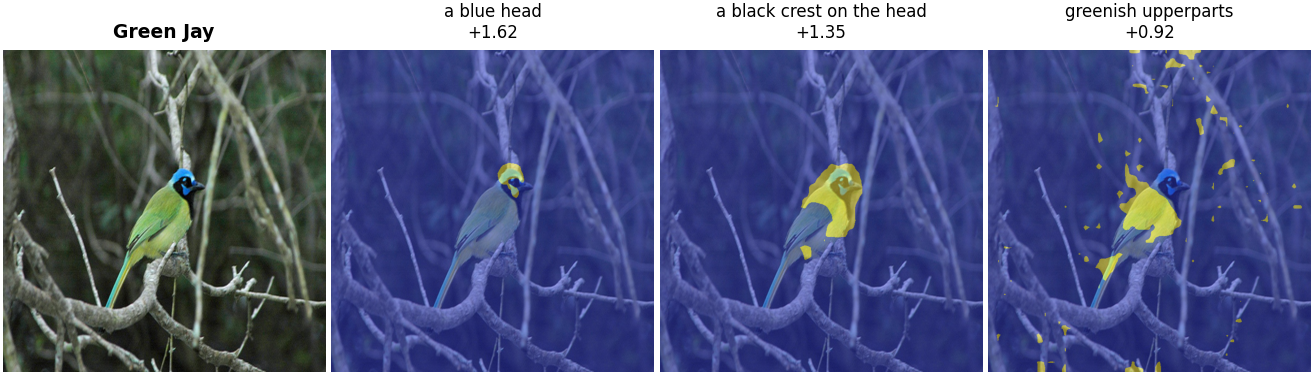}
\caption{\textbf{Examples on CUB-200} (sequential bottleneck, 76.3\%).
Each row shows a test image predicted correctly with a probability of at least 0.9, and its three most contributing concepts with their contribution to the class logit and their map thresholded at 0.5 (yellow).}
\label{fig:pos_cub}
\end{figure*}

\begin{figure*}[!tp]
\centering
\includegraphics[width=0.73\textwidth]{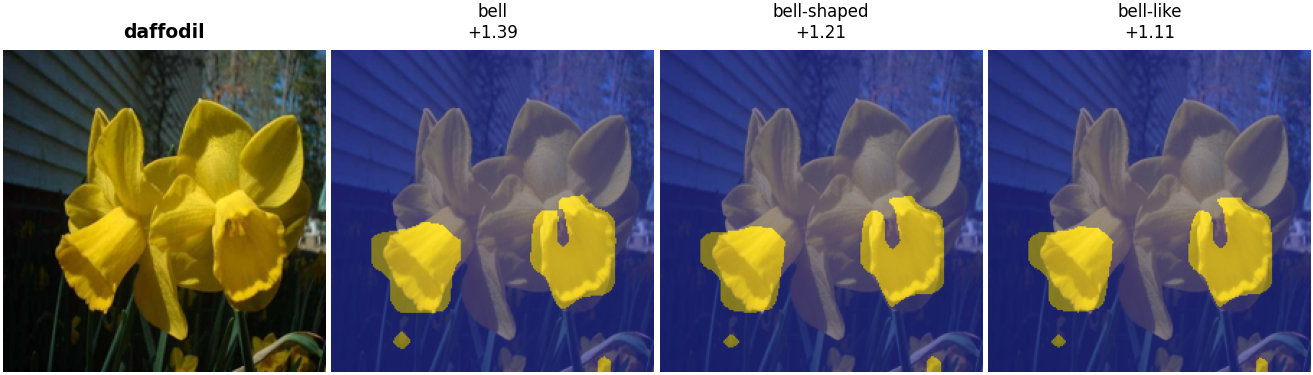}\\[2pt]
\includegraphics[width=0.73\textwidth]{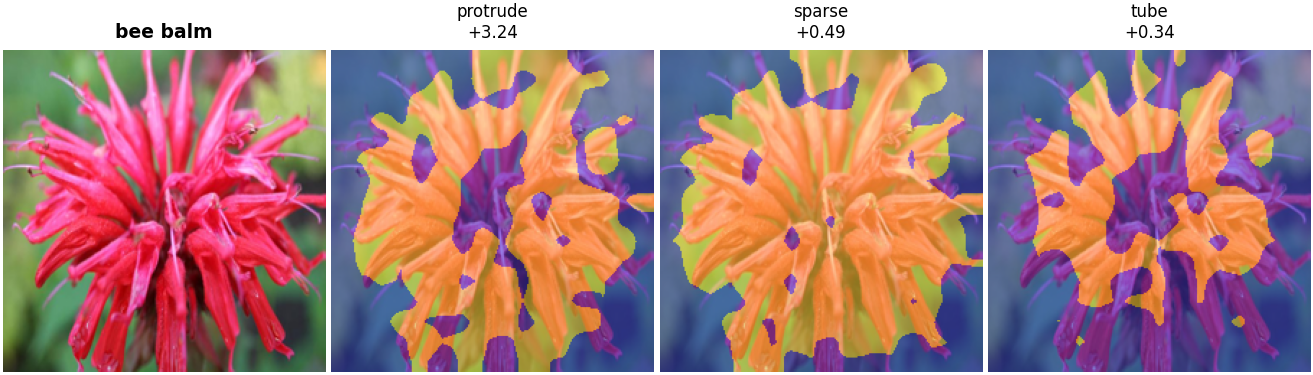}\\[2pt]
\includegraphics[width=0.73\textwidth]{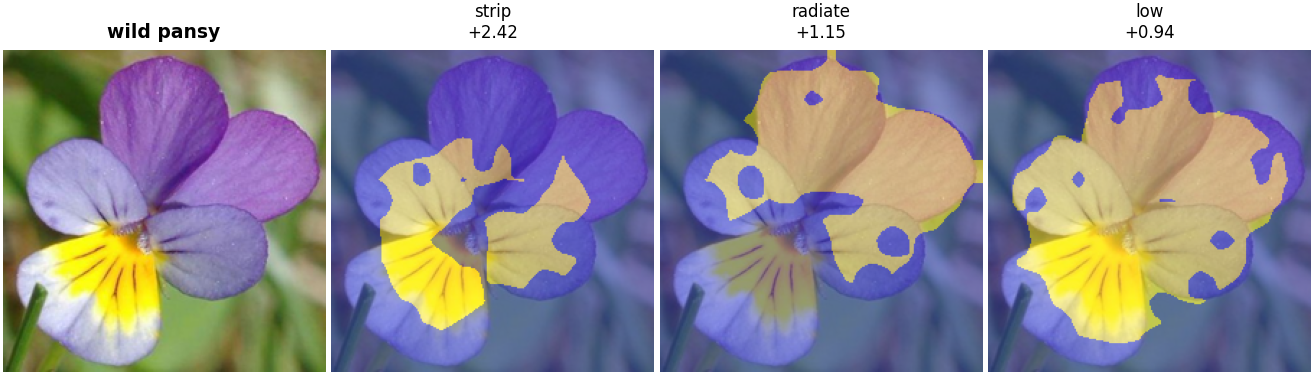}
\caption{\textbf{Examples on Flowers-102} (bottleneck over the model's own 1,269 caption-learned words, 98.4\%).
Display as in \cref{fig:pos_cub}.}
\label{fig:pos_flowers}
\end{figure*}

\paragraph{Examples.}
\Cref{fig:pos_cub,fig:pos_flowers} show how the two bottlenecks explain test images predicted correctly with a probability of at least 0.9.
For each image, we show the three concepts that contribute most to the predicted class, each with its activation map.
The contribution of a concept is its standardized score times the head weight of the class, so the contributions and the bias sum to the logit.
On CUB, the color and shape concepts fall on the bird: \emph{a blue head} marks the head of the Green Jay, and \emph{a reddish-brown body} the back and tail of the Brown Thrasher.
On Flowers, the concepts are the model's own caption words, and their maps mark the structures they name: \emph{bell}, \emph{bell-shaped} and \emph{bell-like} mark the trumpets of the daffodils, \emph{protrude} the tubular petals of the bee balm, and \emph{strip} the striped lower petal of the wild pansy.

\section{Ablations and analyses}
\label{sec:supp-ablations}

\begin{figure}[!tbp]
\centering
\includegraphics[width=0.92\linewidth]{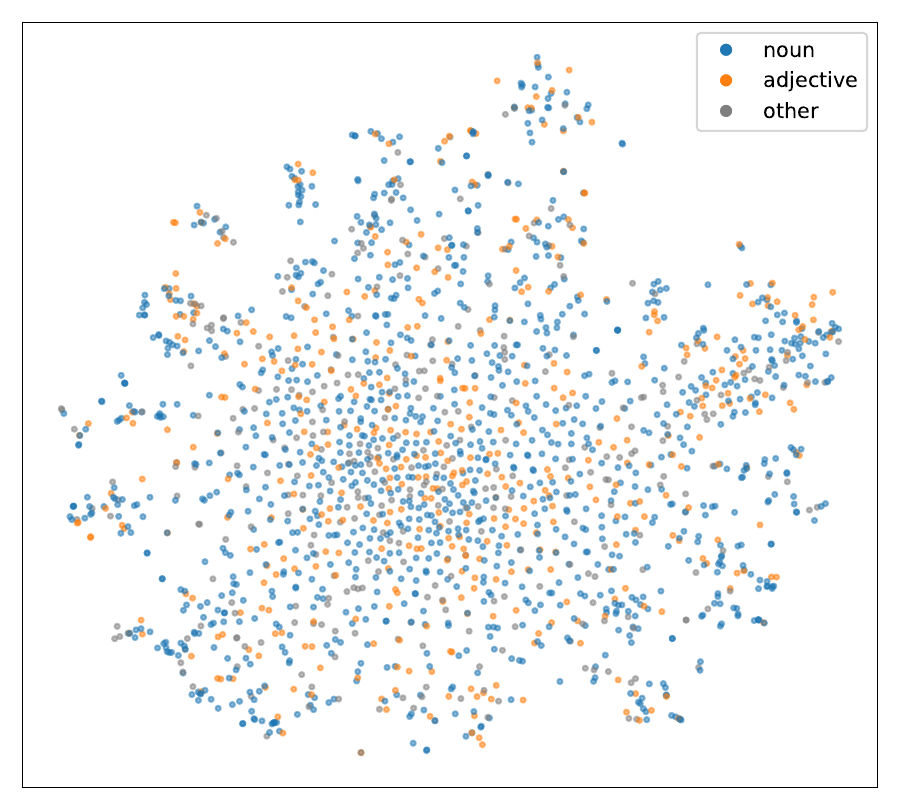}\\[2pt]
\includegraphics[width=0.92\linewidth]{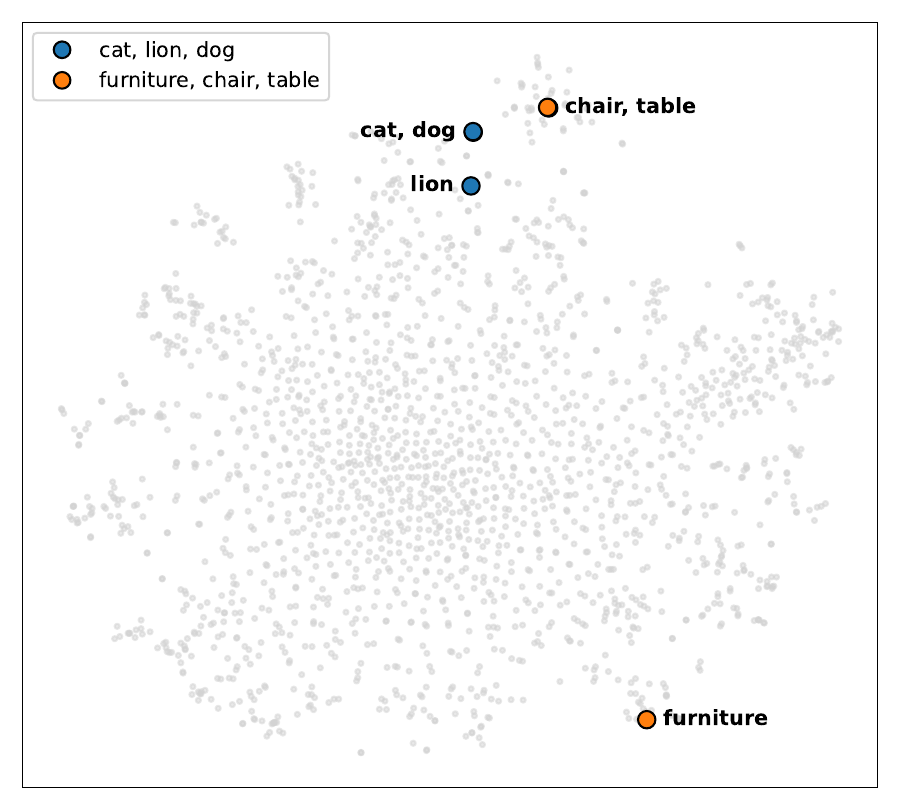}
\caption{\textbf{t-SNE of the learned prototypes} of the final model.
The upper panel colors 2,006 vocabulary words by part of speech, and the lower panel marks two semantic groups among the same words.
The prototypes neither collapse nor cluster by part of speech.
\emph{Cat}, \emph{dog}, \emph{chair} and \emph{table} land in one region, while the category word \emph{furniture} lies apart from its members.}
\label{fig:tsne}
\end{figure}

We first analyze the prototype space of the final model (\cref{tab:nn,fig:tsne}).
We then report ablations of the objective, the caption target, the pooling and the mask, which were run with an initial implementation of \our{}.

\begin{table*}[!tp]
\centering\small\setlength{\tabcolsep}{4pt}
\caption{\textbf{Nearest neighbors in CLIP space and in prototype space}, by cosine similarity over the 15,858 vocabulary words, top eight in order, as returned (misspellings are vocabulary entries).
Overlap counts the words shared by the two lists.}
\label{tab:nn}
\begin{tabular}{l>{\raggedright\arraybackslash}p{6.9cm}>{\raggedright\arraybackslash}p{6.9cm}c}
\toprule
Word & CLIP space $c_v$ & Prototype space $g_\phi(c_v)$ & Overlap \\
\midrule
pretzel & precious, hazel, p, peopel, squeezable, peculiar, ot, nozel & sugary, caramel, sanwich, scrumptious, crumble, sandwiche, delicious-looking, crusty & 0/8 \\
cat & cats, kitty, meow, feline, housecat, catfood, chat, kitten & paw, dog, whisker, eye, fur, ear, nose, bear & 0/8 \\
chair & armchair, lawnchair, chaise, seat, throne, wheelchair, seating, seated & sit, bench, table, couch, seat, sofa, wooden, cushion & 1/8 \\
umbrella & umbrellas, umbrells, unbrella, parasol, umbrellla, rainfall, unique, umbella & rain, open, pink, colorful, purple, tent, canopy, wet & 0/8 \\
giraffe & giraffee, girafe, giraffes, giraff, giraffees, giraffa, giraffs, girafee & spot, neck, horn, zebra, mane, zoo, long, eat & 0/8 \\
skateboard & skateboarding, skateboarder, skate, skateborad, skateboad, skatebaord, skaterboard, skater & skate, skateboarder, skater, trick, ramp, board, wheel, skateboarding & 4/8 \\
wooden & wood, wood-like, woodwork, wood-grain, woodn, woodsy, woodgrain, wood-burning & wood, table, make, chair, metal, floor, sit, bench & 1/8 \\
striped & stripe, stripy, pin-striped, white-striped, striping, pinstriped, slatted, stripped & strip, stripe, plaid, zebra, pattern, polka, fabric, checkered & 1/8 \\
\bottomrule
\end{tabular}
\end{table*}

\begin{table*}[!tp]
\centering\small\setlength{\tabcolsep}{5pt}
\caption{\textbf{Ablation of the training objective} (mIoU, \%).
The first block is the final model (\cref{tab:ris}) and two ablations of it.
All other rows come from an initial implementation, which differs from it in three ways (see text).
Rows within each block are directly comparable, but across blocks they are not.
SK is Sinkhorn--Knopp balancing, and the ViT-B and ViT-L blocks use the corresponding DINOv2 backbone.
KL is far stronger than JSD, and once SK and KoLeo are present, adding InfoNCE changes mIoU by at most 0.2 and no alternative regularizer helps.
On the final model, removing SK and KoLeo costs 0.6--1.2 points on every split, and mean pooling over all patches instead of top-$k$ pooling costs 7--11.}
\label{tab:ablloss}
\begin{tabular}{l c ccc ccc}
\toprule
& RefCOCOg & \multicolumn{3}{c}{RefCOCO} & \multicolumn{3}{c}{RefCOCO+} \\
\cmidrule(lr){2-2}\cmidrule(lr){3-5}\cmidrule(lr){6-8}
Objective & val & val & testA & testB & val & testA & testB \\
\midrule
\multicolumn{8}{l}{\textit{Final model (ViT-L with registers)}} \\
\rowcolor{gray!15}KL + SK + KoLeo (\our{}) & 21.6 & 22.2 & 22.9 & 21.8 & 21.8 & 22.5 & 21.8 \\
\quad KL only (no SK, no KoLeo) & 20.4 & 21.4 & 22.1 & 21.2 & 20.8 & 21.4 & 21.0 \\
\quad mean pooling instead of top-$k$ & 12.2 & 13.1 & 12.0 & 15.1 & 12.9 & 12.0 & 14.9 \\
\midrule
\multicolumn{8}{l}{\textit{Initial implementation, ViT-B}} \\
JSD & 14.6 & 14.7 & 15.3 & 15.3 & 15.0 & 15.4 & 15.6 \\
KL & 18.9 & 18.5 & 17.8 & 20.8 & 18.4 & 17.7 & 21.0 \\
KL + InfoNCE & 19.6 & 19.8 & 20.1 & 20.8 & 20.0 & 20.2 & 21.2 \\
\midrule
\multicolumn{8}{l}{\textit{Initial implementation, ViT-L}} \\
KL + InfoNCE & 20.0 & 20.3 & 20.3 & 21.0 & 20.2 & 20.1 & 21.3 \\
KL + InfoNCE + SK + KoLeo & 20.6 & 20.5 & 20.7 & 21.0 & 20.6 & 20.7 & 21.4 \\
KL + SK + KoLeo & 20.4 & 20.4 & 20.5 & 21.1 & 20.5 & 20.5 & 21.4 \\
\quad + MSN & 20.4 & 20.3 & 20.3 & 21.1 & 20.3 & 20.2 & 21.4 \\
\quad + iBOT & 20.4 & 20.4 & 20.5 & 21.1 & 20.5 & 20.5 & 21.4 \\
KL + SK + SIGReg & 20.0 & 20.4 & 20.5 & 21.1 & 20.3 & 20.2 & 21.5 \\
KL + SK + VICReg & 19.9 & 20.3 & 20.4 & 21.1 & 20.3 & 20.2 & 21.4 \\
\bottomrule
\end{tabular}
\end{table*}

\paragraph{Prototype space.}
The grounding function reorganizes the CLIP text space rather than copying it.
For seven of the eight words in \cref{tab:nn}, the eight nearest neighbors of the prototype $g_\phi(c_v)$ share at most one word with those of $c_v$ in CLIP space.
CLIP's neighbors are spelling variants and orthographic look-alikes (\emph{giraffee}, \emph{girafe}), while the prototype's neighbors describe what the object looks like and where it appears: the spots, neck and zoo of a giraffe, the paws and whiskers of a cat, the rain an umbrella is opened in.
Attributes move to the objects and patterns they describe: \emph{wooden} to \emph{table}, \emph{chair} and \emph{floor}, \emph{striped} to \emph{plaid}, \emph{zebra} and \emph{checkered}.
The exception is \emph{skateboard}, which keeps four of its CLIP neighbors, all words for the activity itself (\emph{skate}, \emph{skater}, \emph{skateboarder}, \emph{skateboarding}), and adds \emph{trick}, \emph{ramp} and \emph{wheel}.

\Cref{fig:tsne} shows no part-of-speech clustering and no collapse.
\emph{Cat}, \emph{dog}, \emph{chair} and \emph{table}, objects that share indoor scenes, land in one region with \emph{lion} next to them, while the category word \emph{furniture} lies far from its members.

\paragraph{Initial implementation.}
Unless stated otherwise, the remaining analyses were obtained with an initial implementation of \our{} and are reported for completeness.
This implementation differs from the final model in three ways.
Its caption target was fixed: the word distribution pooled over all region descriptions of an image, the same at every step, instead of $m{=}5$ descriptions redrawn each time the image is seen.
Its backbone was DINOv2 ViT-L/14 without registers (ViT-B/14 for the \textit{ViT-B} rows of \cref{tab:ablloss}), instead of ViT-L/14 with registers.
It was trained with an earlier version of our code.
The objective (KL with Sinkhorn--Knopp and KoLeo) and the architecture of the grounding function were the same.
Its configuration with this objective reaches 20.4 on RefCOCOg val, against 21.6 for the final model (first row of \cref{tab:ablloss}).
The three differences changed together, so this gap cannot be attributed to any one of them.
We therefore use the initial implementation only to compare objectives with each other, and the ranking of objectives is what the ablation supports.

\paragraph{Objective.}
\Cref{tab:ablloss} isolates the parts of the objective.
A KL target is far stronger than a symmetric JSD one.
Once Sinkhorn--Knopp and KoLeo are present, an added InfoNCE term changes mIoU by at most 0.2, so we omit it.
Adding MSN \cite{msn} or iBOT \cite{ibot}, or replacing KoLeo by SIGReg \cite{lejepa} or VICReg \cite{vicreg}, does not help.
The two regularizers also help the final model.
Training it with KL alone, without Sinkhorn--Knopp and KoLeo, lowers RefCOCOg val from 21.6 to 20.4, and every split by 0.6--1.2 points (\cref{tab:ablloss}).
Each of these drops is significant in a paired image-level bootstrap.

\paragraph{Target and pooling.}
A target over individual words beats treating each caption as one unit (RefCOCOg val 18.9 vs.\ 16.6) and matches their combination (18.8).
Top-$k$ pooling with $k{=}1$ and $k{=}5$ gives identical results (19.6), so the exact number of pooled patches matters little in this range, and we keep $k{=}5$.
Pooling over a few patches is what matters.
On the final model, mean pooling over all patches instead of top-$k$ pooling lowers RefCOCOg val from 21.6 to 12.2, and every split by 7--11 points (\cref{tab:ablloss}).
As a control, training each image with another image's captions degrades every split.

\paragraph{Mask refinement.}
Keeping only the largest connected component changes mIoU by at most 0.3.
Replacing the mask by the Segment Anything \cite{sam} proposal that best overlaps our own thresholded mask (not the ground truth) with IoU $\ge0.5$ raises RefCOCOg val to 21.3, at the cost of hours per split, so we do not use it.
\FloatBarrier

\end{document}